\documentclass[10pt,twocolumn,letterpaper]{article}

\usepackage[pagenumbers]{cvpr}

\usepackage{array}
\usepackage{colortbl}
\usepackage{threeparttable}
\usepackage{multirow}
\usepackage{enumitem}
\usepackage{siunitx}
\usepackage{comment}
\usepackage{afterpage}
\definecolor{cvprblue}{rgb}{0.21,0.49,0.74}
\newcommand{\sysname}{MiND-SLAM\xspace}
\usepackage{tikz}
\usetikzlibrary{positioning,arrows.meta,calc}

\DeclareSIUnit\frame{frame}
\DeclareSIUnit[quantity-product={}]\percent{\%}
\DeclareSIUnit{\nothing}{\relax}
\DeclareSIUnit{\fps}{frame/s}
\DeclareSIUnit{\frame}{frame}
\DeclareSIUnit{\mac}{MAC}

\usepackage{circledsteps}
\definecolor{gray}{HTML}{4D4D4D}
\newcommand\numberincircle[1]{\Circled[inner color=white, outer color=white, fill color=gray]{#1}}

\usepackage[pagebackref,breaklinks,colorlinks,allcolors=cvprblue,hypertexnames=false]{hyperref}

\title{MiND-SLAM: A Microcontroller-deployable Neural Dense SLAM}

\author{
Luca Crupi$^{1}$ \qquad Lorenzo Lamberti$^{1,2}$ \qquad Alessandro Giusti$^{1}$ \qquad Daniele Palossi$^{1,2}$\\[4pt]
$^{1}$IDSIA, SUPSI, Lugano, Switzerland \qquad $^{2}$IIS, ETH Z\"urich, Switzerland
}

\hypersetup{
  pdftitle={MiND-SLAM: A Microcontroller-deployable Neural Dense SLAM},
  pdfauthor={Luca Crupi, Lorenzo Lamberti, Alessandro Giusti, Daniele Palossi}
}

\begin{document}
\maketitle
\begin{abstract}
We present MiND-SLAM, the first neural dense SLAM system that runs entirely on an ultra-low-power microcontroller unit (MCU): a device 3--4 orders of magnitude less capable than the GPUs required for existing approaches.
Neural SLAM algorithms track camera poses and learn a signed distance function to encode the map implicitly in the network parameters, requiring up to several \SI{}{\giga\byte} of memory.
MiND-SLAM builds upon the state-of-the-art Co-SLAM and redefines it with several key contributions, from efficient keyframe selection and pixel sampling to backpropagation-free pose refinement and quantization-aware learning.
Compared to Co-SLAM and tested on \emph{TUM RGB-D}, \emph{Replica}, and \emph{Synthetic} datasets, our work achieves a massive reduction in the memory footprint (up to 437$\times$ less) and in computation (up to 417$\times$ fewer Ops/frame) with a small increase in trajectory error (worst case: from 0.9 to \SI{2.2}{\centi\meter} on \emph{Replica}) and map error (worst case: from 2.7 to \SI{4.6}{\centi\meter} on \emph{Synthetic}).
Finally, deployed on a GWT GAP9 MCU, MiND-SLAM runs at \SI{1.9}{\frame\per\second} within only \SI{56}{\milli\watt}, i.e., 5700$\times$ smaller power envelope than an NVIDIA RTX4080 GPU (at peak), opening unprecedented research directions in resource-constrained robotics and battery-powered embedded systems.

\end{abstract}

\section{Introduction}
\label{sec:introduction}
\suppressfloats[t]
\begin{figure}[t]
  \centering
  \includegraphics[width=\columnwidth]{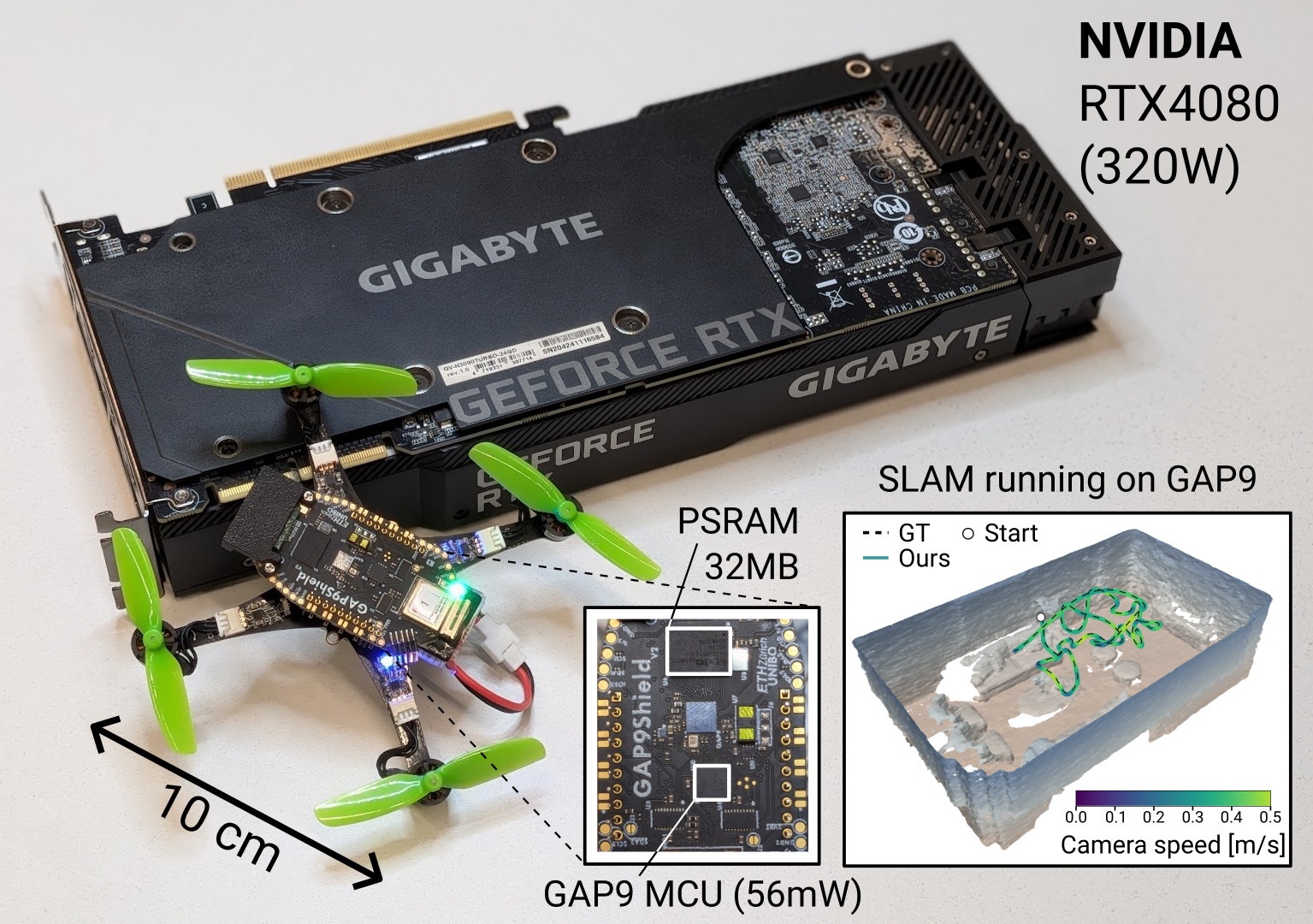}
  \caption{Visual comparison of a nano-drone hosting a sub-\SI{100}{\milli\watt} GAP9 MCU and a map reconstructed running \sysname on it vs. a Watt-scale NVIDIA RTX GPU.}
  \label{fig:teaser}
\end{figure}

Miniaturized robots, such as nano-quadrotors, and wearable devices, such as smart glasses, are an emerging class of devices of growing importance~\cite{9870000, 9720526}.
In many real-life scenarios, these platforms need to localize themselves in 3D space and map the geometry of their surroundings.
For example, a nano-quadrotor~\cite{10380668} needs a dense 3D map to plan collision-free paths and explore unknown, GPS-denied environments~\cite{niculescu2023nanoslam}, while smart glasses need accurate 3D localization and scene geometry to anchor virtual content in the real world and handle occlusions in augmented reality~\cite{macedo2023occlusion}.
However, these devices' small size and limited battery capacity force them to rely on ultra-low-power (ULP) microcontroller units (MCUs) to process their perception pipelines~\cite{11616705}.
These processors are orders of magnitude less powerful than standard GPUs~\cite{csm2023Lin}: they have only a few tens of \SI{}{\mega\byte} off-chip memory and typically operate within a power budget below \SI{100}{\milli\watt}, compared to tens of \SI{}{\giga\byte} and consuming 100s of \SI{}{\watt}, as shown in \Cref{fig:teaser}.

We present \sysname, the first neural dense 3D RGB-D simultaneous localization and mapping (SLAM) system that runs entirely on an MCU.
Existing methods either require too much memory and computation to run on MCUs, or lack key functionality, such as estimating both the 3D camera trajectory and a dense 3D map of the scene.
To achieve this goal, we build on Co-SLAM~\cite{wang2023coslam}, a State-of-the-Art approach that is designed for GPUs, and adapt it in five main ways: \textit{i}) relevance-based pixel sampling; \textit{ii}) backpropagation-free camera tracking; \textit{iii}) disjoint optimization of map and pose; \textit{iv}) quantized storage of the learning state; \textit{v}) gradient-informed keyframe storage and replacement strategy.
\textbf{Our main contribution is the design, implementation, and deployment on a GWT GAP9 MCU of the resulting system}, which represents the first dense 3D neural SLAM running on an ULP processor with a small accuracy loss compared to GPU-class algorithms.

Evaluated on standard benchmarks (\emph{TUM RGB-D}~\cite{sturm2012tum}, \emph{Replica}~\cite{straub2019replica}, and \emph{Synthetic}~\cite{azinovic2022neural}), \sysname reaches a median absolute trajectory error (ATE) of 2.83, 2.18, and \SI{3.12}{\centi\metre}, respectively.
In comparison, Co-SLAM (i.e., requiring 70--437$\times$ more memory and 175--417$\times$ more operations per frame) yields 2.84, 0.93, and \SI{1.96}{\centi\metre} on the same data.
Deployed on the GAP9 MCU, \sysname runs at \SI{1.9}{\frame\per\second} with an average power of \SI{56}{\milli\watt}, whereas Co-SLAM runs at \SI{6.1}{\frame\per\second} on an NVIDIA RTX~4080 GPU drawing \SI{114}{\watt} on the same sequence, i.e., \sysname uses about 630$\times$ less energy per frame.
Our \sysname represents a first step toward first-class perception capabilities, such as 3D dense SLAM, for miniaturized robots and wearable devices, until now possible only on much larger, more expensive, and more power-hungry platforms.

\section{Related work} \label{sec:related_works}

SLAM algorithms estimate the pose of a camera over time---hereafter called \textit{tracking}---while building a map of the environment, i.e., mapping~\cite{cadena2016past}.
In this work, we focus on dense 3D SLAM algorithms, as they provide richer and finer-grained reconstruction of the environment than sparse SLAM and are more robust to limited visual features and motion blur~\cite {cadena2016past}.
However, dense 3D scene reconstruction comes with significant memory and computational requirements, which demand high-end power-hungry GPUs or dedicated application-specific integrated circuits (ASICs), as reported in~\Cref{tab:related}.
So far, these requirements have prevented sub-\SI{100}{\milli\watt} ULP MCU-class devices from tackling 3D dense SLAM algorithms, limiting their usage either to tracking-only, such as in visual odometry tasks~\cite{scaramuzza2011visual, klenk2024devo}, or mapping-only, like in neural radiance fields applications~\cite {xie2022neural, mildenhall2020nerf}.

\begin{table}[t]
\centering
\footnotesize
\setlength{\tabcolsep}{2.2pt}
\begin{threeparttable}
\IfFileExists{tables/related_works_table.tex}{\begin{tabular*}{\columnwidth}{@{\extracolsep{\fill}}lcccr@{}}
\toprule
Method & Mapping & Tracking & Platform & Power [\SI{}{\watt}]\\
\midrule
iMAP\tnote{*}~\cite{sucar2021imap} & 3D & $\checkmark$ & RTX3090 & 320 \\
NICE-SLAM~\cite{zhu2022niceslam} & 3D & $\checkmark$ & RTX3090 & 320 \\
ESLAM~\cite{johari2023eslam} & 3D & $\checkmark$ & RTX3090 & 320 \\
Point-SLAM~\cite{sandstroem2023pointslam} & 3D & $\checkmark$ & RTX2080 Ti & 250 \\
SplaTAM~\cite{keetha2024splatam} & 3D & $\checkmark$ & RTX3080 Ti & 350 \\
Co-SLAM~\cite{wang2023coslam} & 3D & $\checkmark$ & RTX3090 Ti & 450 \\
\midrule
Navion~\cite{suleiman2019navion} & $\times$ & $\checkmark$ & ASIC & 0.002 \\
Space-Mate~\cite{park2024spacemate} & 3D & $\checkmark$ & ASIC & 0.304 \\
\midrule
NanoSLAM~\cite{niculescu2023nanoslam} & 2D & $\checkmark$ & GWT GAP9 & 0.088 \\
LEVIO~\cite{kuhne2026levio} & $\times$ & $\checkmark$ & GWT GAP9 & $<$0.100 \\
TinyDEVO~\cite{marchei2026tinydevo} & $\times$ & $\checkmark$ & GWT GAP9 & 0.086 \\
Tiny-DroNeRF~\cite{carboni2026tinydronerf} & 3D & $\times$ & GWT GAP9 & 0.060 \\
\textbf{\sysname{} (ours)} & \textbf{3D} & $\checkmark$ & \textbf{GWT GAP9} & 0.056 \\
\bottomrule
\end{tabular*}
}{}
\begin{tablenotes}[flushleft]\scriptsize\raggedright
\item[*] iMAP does not provide open code; we used NICE-SLAM~\cite{zhu2022niceslam} instead.
\end{tablenotes}
\end{threeparttable}
\caption{Prior work on dense mapping and camera tracking, with the computing platform and its power consumption. For GPU-based systems, we report their peak power consumption.}
\label{tab:related}
\end{table}

\textbf{Visual odometry} (VO) estimates the system’s state, i.e., camera poses, by processing a continuous stream of images, often improved with inertial information, without producing a map~\cite{scaramuzza2011visual}.
Surveying VO methods running on MCUs, LEVIO~\cite{kuhne2026levio} runs at \SI{20}{\frame\per\second} within \SI{100}{\milli\watt} on a GAP9 MCU, saving memory with a sparse set of 3D points in the form of ORB features.
TinyDEVO~\cite{marchei2026tinydevo}, a compressed version of the GPU-based DEVO~\cite{klenk2024devo}, runs VO at \SI{1.2}{\frame\per\second}, on a GAP9, consuming \SI{86}{\milli\watt}.
Finally, Navion~\cite{suleiman2019navion} estimates VIO poses from stereo images at \SI{20}{\frame\per\second} with an average power of \SI{2}{\milli\watt}, but relies on a custom-designed ASIC chip.
Despite the effort in porting VO workloads on MCUs, these systems keep at most sparse landmarks and do not produce dense 3D maps of the environment.

\textbf{Neural radiance fields} (NeRFs) are neural-network-based representations of a 3D scene that can synthesize realistic images of that scene from arbitrary viewpoints by learning a continuous mapping from 3D viewing poses (positions and directions) to volumetric density and color values~\cite{xie2022neural}.
Among many computation-/memory-intensive NeRF algorithms~\cite{mildenhall2020nerf}, Instant-NGP~\cite{muller2022instant} and BiRF~\cite{shin2023birf} reduce the training time from days to minutes by storing learned features in a multi-resolution hash grid.
Hash grids are 3D grids whose elements (vertices) are mapped to entries of fixed-size tables of feature vectors~\cite{mildenhall2020nerf}; these tables are stored in FP16 for Instant-NGP and in binary for BiRF, while both algorithms train a full-precision copy of them, requiring a GPU-class device.

Looking at the on-device training of MCUs with a few \SI{}{\mega\byte} of memory, most approaches fine-tune only a few layers of a pretrained network~\cite{lin2022ondevice, cereda2024trainingfly, deutel2024fqt}.
Tiny-DroNeRF~\cite{carboni2026tinydronerf}, running on a GAP9 MCU, trains a neural field with \SI{21}{\mega\byte}, relying on pre-computed camera poses offline, and requiring more than \SI{1}{\hour}.
In this regard, our \sysname marks a significant step forward, tackling a dense 3D SLAM task, storing its hash grid and Adam-optimized moments in INT8 and its gradients in INT16, without any full-precision copy.

\textbf{Dense 3D SLAM} methods use compute-/memory-expensive voxel grids, such as KinectFusion~\cite{newcombe2011kinectfusion} and Bylow et~al.~\cite{bylow2013sdf} that run on GPUs, and Canelhas et~al.~\cite{
canelhas2013sdftracker} that align depths to voxel grids of truncated signed distance field (TSDF) on CPUs.
In contrast, neural SLAM approaches replace the voxel grids with a NeRF trained online whose memory grows with the size of the scene.
Different works use different methods to learn the map: iMAP~\cite{sucar2021imap} stores it in a multilayer perceptron (MLP), NICE-SLAM~\cite{zhu2022niceslam} in feature grids, ESLAM~\cite{johari2023eslam} in feature planes, Point-SLAM~\cite{sandstroem2023pointslam} in points that carry learned features, SplaTAM~\cite{keetha2024splatam} in 3D Gaussians, and Co-SLAM~\cite{wang2023coslam} stores its features in a hash grid.

To learn the map and track the camera poses, these systems back-propagate a rendering error, which requires an internal state accounting for the map, its gradients, the Adam moments, and keyframes.
This state inflates the memory, up to \SI{16.8}{\giga\byte} (ESLAM), and requires up to \SI{120}{\tera\nothing} multiply-and-accumulate (MAC) operations (iMAP).
On a Jetson AGX Orin, NICE-SLAM takes \SI{13}{\second} to map each frame~\cite{jiang2023h2mapping}, and Gaussian-splatting SLAM uses more than \SI{16}{\giga\byte}, requiring \SI{15}{\watt}~\cite{galagain2026semantic}.

In the ultra-low power envelope, only a few previous works addressed SLAM: Space-Mate~\cite{park2024spacemate} employs a custom-designed ASIC processor to execute a neural SLAM algorithm at \SI{32.85}{\frame\per\second} within \SI{303.5}{\milli\watt}, and NanoSLAM~\cite{niculescu2023nanoslam} runs 2D SLAM on a GAP9 requiring \SI{87.9}{\milli\watt}.
Our \sysname represents the first example of dense 3D neural SLAM on a sub-\SI{100}{\milli\watt} general-purpose MCU, such as GAP9, requiring \SI{0.072}{\giga MAC \per\frame} at most, consuming only \SI{56}{\milli\watt} and achieving \SI{1.9}{\frame\per\second} tracking throughput.

\section{Background}
\label{sec:background}

\subsection{Co-SLAM}
\label{sec:background:coslam}

Our method builds on Co-SLAM~\cite{wang2023coslam}, which processes RGB-D frames with known camera intrinsics to estimate the camera trajectory and learns a dense map of geometry and color.
We describe its map representation, camera tracking, and joint map and pose refinement.
Co-SLAM's \textbf{map representation} is a learned function: querying the map means providing a 3D position $\mathbf{x}$ in world coordinates and obtaining its predicted signed distance $s(\mathbf{x})$ and RGB color.
The signed distance describes how far the point lies from the nearest surface, with positive values in free space and negative values behind the surface.
Points where $s(\mathbf{x})=0$ form the reconstructed surface.
Co-SLAM learns normalized TSDF targets with truncation distance $\tau$, without clipping its output.

To query the map, Co-SLAM rescales $\mathbf{x}$ to the scene bounds, obtaining $\bar{\mathbf{x}}\in[0,1]^3$, and computes two independent encodings.
The hash-grid encoding retrieves trainable features from the hash tables introduced in \cref{sec:related_works}.
Co-SLAM uses 16 grid resolutions, each storing at most $2^{16}$ entries with two features per entry.
At each resolution, trilinear interpolation blends the features of the eight vertices surrounding the point.
Concatenating the results gives $\boldsymbol{\phi}(\bar{\mathbf{x}})\in\mathbb{R}^{32}$.
The second encoding, called \textit{one-blob encoding}~\cite{muller2019neural}, converts each of the three spatial coordinates into smoothly varying weights over 16 predefined bins, yielding $\mathbf{o}(\bar{\mathbf{x}})\in\mathbb{R}^{48}$ with no trainable parameters.
The geometry decoder is an MLP that receives both encodings and predicts $s(\mathbf{x})$ and an intermediate feature vector.
The color decoder is a second MLP that combines this vector with the one-blob encoding to predict RGB.

During \textbf{tracking}, Co-SLAM initializes the camera pose by assuming constant-velocity motion and refines it against the stored map.
It uniformly samples 1024 pixels, each defining a viewing ray from the camera center into the scene through the camera intrinsics.
Co-SLAM queries the map for 85 points along each ray after transformed into world coordinates using the current pose.
It renders a color and depth for each pixel as weighted averages of the predicted colors and sample depths, respectively.
Co-SLAM uses Adam~\cite{kingma2015adam}, a gradient-based optimizer, to update the camera pose by minimizing a weighted sum of four tracking losses, three of which we define below in \sysname.
For pixel $u$, let $d_u$ denote its measured depth, $z$ a sample depth, and $\mathbf{x}_{u,z}$ the sample's world position under the current pose.
The near-surface SDF loss encourages predictions to match the depth-derived target $(d_u-z)/\tau$:
\begin{equation}
  \mathcal{L}_{\mathrm{sdf}}
  = \frac{1}{M}\sum_{(u,z)\in\mathcal{B}}
    \big(z+\tau s(\mathbf{x}_{u,z})-d_u\big)^2,
  \label{eq:background:sdf_loss}
\end{equation}
where $\mathcal{B}$ contains samples with $|z-d_u|\leq\tau$, and $M$ is the total number of samples in the batch.
The free-space loss encourages a value of $+1$ between the camera and the surface of the TSDF:
\begin{equation}
  \mathcal{L}_{\mathrm{fs}}
  = \frac{1}{M}\sum_{(u,z)\in\mathcal{F}}
    \big(s(\mathbf{x}_{u,z})-1\big)^2,
  \label{eq:background:fs_loss}
\end{equation}
where $\mathcal{F}$ contains samples with $z<d_u-\tau$.
The rendered-depth loss penalizes differences between rendered depths $\hat d_u$ and measurements:
\begin{equation}
  \mathcal{L}_{d}
  = \frac{1}{|\mathcal{V}|}\sum_{u\in\mathcal{V}}
    \big(\hat d_u-d_u\big)^2,
  \label{eq:background:depth_loss}
\end{equation}
where $\mathcal{V}$ contains sampled pixels with valid depth.
During tracking, Co-SLAM keeps the map parameters fixed.

Every five frames, Co-SLAM performs \textbf{mapping} through global bundle adjustment, jointly optimizing map parameters and camera poses over up to 20 iterations.
Mapping reuses observations---pixel positions, measured depths, and RGB colors---from selected past frames, called \textit{keyframes}.
Every fifth frame becomes a keyframe, retaining approximately $5\%$ of its pixels rather than the full images.
Each mapping iteration uniformly samples 2048 stored keyframe observations and additional pixels from the current frame.
The mapping loss adds a feature-smoothness penalty to the tracking losses, discouraging differences between interpolated hash-grid features at nearby 3D positions.
Adam updates the map (hash-grid features and decoder weights) every iteration and accumulates pose gradients over five iterations before updating the poses.

Map parameters, gradients, Adam's moments, and stored keyframe observations form the \textit{learning state}.
Adam's first and second moments are running averages of gradients and squared gradients.
Co-SLAM stores these quantities in 32-bit floating point (FP32), and memory grows as keyframe observations accumulate throughout the sequence.

\subsection{Ultra-low-power MCU} \label{sec:background:platform}

We use the GWT GAP9 SoC~\cite{marchei2026tinydevo, niculescu2023nanoslam}, which pairs a single-core fabric controller with a cluster (CL) of nine RISC-V cores, all running at \SI{370}{\mega\hertz} in our experiments.
The cores compute in FP32 and FP16 and support 4-lane, 8-bit integer single-instruction, multiple-data execution.
The CL shares a \SI{128}{\kilo\byte} L1 scratchpad; both domains share \SI{1.5}{\mega\byte} of on-chip L2 SRAM, and our electronic board adds a \SI{32}{\mega\byte} external octal-SPI PSRAM.
Overall, the \SI{1.5}{\mega\byte} of L2 memory and the cost of double precision dictate three choices in our design: a compact persistent state, explicit placement of the larger buffers in the external memory, and arithmetic restricted to int8, int16, and FP32

\begin{figure*}[t]
    \centering
    \includegraphics[width=1\linewidth]{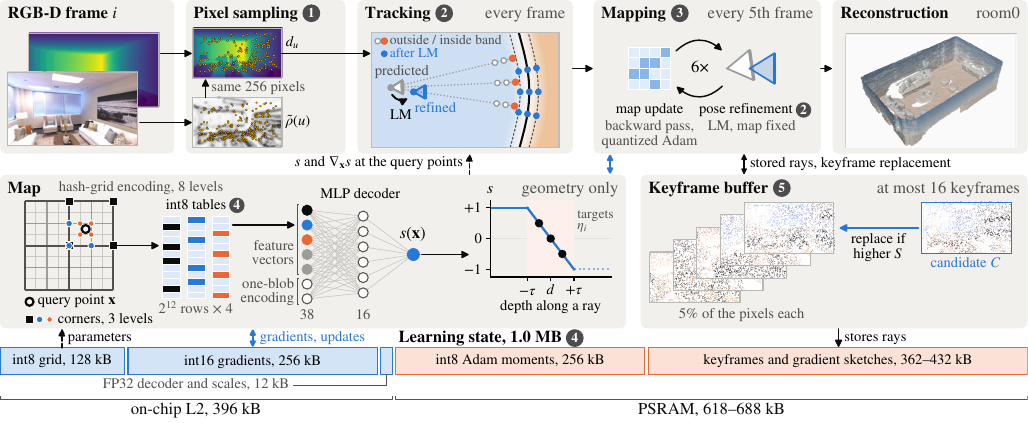}
    \caption{Overview of \sysname, highlighting our five contributions compared to Co-SLAM~\cite{wang2023coslam}: relevance-based pixel sampling~\numberincircle{1}, backpropagation-free tracking~\numberincircle{2}, alternated map and pose optimization~\numberincircle{3}, quantized learning state~\numberincircle{4}, and keyframe replacement~\numberincircle{5}.}
    \label{fig:mind-slam}
\end{figure*}

\section{Method}
\label{sec:method}

\Cref{fig:mind-slam} summarizes the inference loop of \sysname and our 5 novel contributions (\numberincircle{1}, \numberincircle{2}, \numberincircle{3}, \numberincircle{4}, \numberincircle{5}) compared to Co-SLAM~\cite{wang2023coslam}, explained in the next subsections.
The supplementary material provides the derivations, parameter choices, and implementation of each component.

\subsection{Relevance-based pixel sampling}
\label{sec:method:sampling}

Co-SLAM samples pixels uniformly at random.
With our small budget of rays, we prefer to spend most samples on edges and textured regions, while still covering textureless surfaces.
We therefore sample each pixel with a probability that depends on the image content.
To compute this probability, we convert the image to grayscale, downsample it by a factor of two, and filter it with a difference of Gaussians, i.e., we subtract a strongly blurred copy of the image from a lightly blurred one: the light blur removes pixel noise, and subtracting the strong blur removes slow changes in brightness, leaving edges and texture.
Finally, we define the relevance $\tilde{\rho}(u)$ of pixel $u$ as the squared gradient magnitude of the filtered image, averaged over a $3 \times 3$ window. Finally, we normalize the relevance to $[0, 1]$ and upsample it to full resolution.
We sample pixel $u$ with probability:
\begin{equation}
  p(u)=(1-\lambda)\,\underbrace{\frac{\tilde\rho(u)}{\sum_{u'}\tilde\rho(u')}}_{\text{relevance}}+\lambda\,\underbrace{\frac{1}{N}}_{\text{uniform}},
  \label{eq:band}
\end{equation}
where $u'$ ranges over all $N$ image pixels.
The relevance term favors edges or texture, while the uniform term samples also from textureless regions.
The weight $\lambda \in [0, 1]$ balances the two terms.
We empirically set $\lambda = 0.3$.

\subsection{Backpropagation-free tracking}
\label{sec:method:tracking}

Co-SLAM tracks the camera by rendering color and depth from 85 points along each of 1024 rays, which is prohibitive for an MCU.
We instead query only three points per ray and compare their SDF values directly with their signed distances from the measured surface~\cite{bylow2013sdf, huang2021difusion, pan2024pinslam, johari2023eslam}, so our tracker renders neither depth nor color.
Inspired by PIN-SLAM~\cite{pan2024pinslam}, we also replace the Adam optimizer with Levenberg--Marquardt (LM)~\cite{marquardt1963algorithm}.
At its first iteration, Adam moves each pose parameter by the full learning rate in the direction of its gradient, whatever the size of that gradient, so even a small required correction receives a full step.
LM computes the six pose parameter corrections jointly by solving a $6\times6$ damped linear system based on a linear approximation of the residuals.
This matters because, for points at similar depths, a small camera rotation shifts the query points almost as a translation would, so updating rotation and translation separately oscillates and requires many iterations to converge to a local minimum.

For each frame, we select, with the probability in \cref{eq:band}, 256 pixels, corresponding to 256 rays.
For each selected pixel with a measured depth $d_u$, we evaluate the SDF of the map at the three points at depths $d_u-\tau/2$, $d_u$, and $d_u+\tau/2$ along its ray, i.e., in front of, on, and behind the measured surface, with target SDF values $\eta_i$ of $+0.5$, $0$, and $-0.5$, where $\tau$ is the truncation distance.
We estimate the camera pose by minimizing the mean squared difference between the map predictions $s(\mathbf{x}_i)$ and these targets $\eta_i$:
\begin{equation}
  \mathcal{L}_{\mathrm{track}}
  = \frac{1}{M}\sum_{i=1}^{M}
    \big(s(\mathbf{x}_i)-\eta_i\big)^2,
  \label{eq:track_loss}
\end{equation}
where $M\leq768$ is the number of query points (three for each of the 256 selected pixels with a measured depth) and $\mathbf{x}_i$ is the world position of the $i$-th point given the estimated camera pose.%
We predict the initial pose with a constant-velocity model and refine it with at most five accepted LM steps.
Each step evaluates $s$ and $\nabla_{\mathbf{x}}s$ at the query points, obtains the pose Jacobian by the chain rule with the map fixed, as in Co-SLAM, and solves the damped $6\times6$ system by Cholesky factorization in FP32.
If the new pose does not lower the loss, we increase the damping and retry, for at most eight trials per step.

\subsection{Alternated map and pose optimization}
\label{sec:method:mapping}

We replace Co-SLAM's joint optimization with alternating Adam updates for the map and the LM optimizer refining the camera poses with the map fixed.
We keep Adam for the map because its many parameters allow only a first-order step, for which one backward pass gives the gradient of the total loss.
A pose has only six parameters, so we refine it with LM, but on the mapping loss over the rays of its own frame, which needs neither a backward pass nor Adam moments for the poses.
Every five input frames, we perform a mapping step consisting of six iterations.
We remove the color reconstruction and feature-smoothness terms and combine the depth-based losses:
\begin{equation}
  \mathcal{L}_{\mathrm{map}}
  = w_{\mathrm{sdf}}\mathcal{L}_{\mathrm{sdf}}
  + w_{\mathrm{fs}}\mathcal{L}_{\mathrm{fs}}
  + w_d\mathcal{L}_d.
  \label{eq:map_loss}
\end{equation}
where the weights $w$ control each term's contribution.

In each iteration, we first compute the map gradients by back-propagating $\mathcal{L}_{\mathrm{map}}$ over the full ray batch, then update the map parameters using our quantized Adam optimizer (\cref{sec:method:learning}).
We then refine the pose of each frame represented in the batch independently, evaluating $\mathcal{L}_{\mathrm{map}}$ using only the rays sampled from that frame.
We allow at most one LM trial per pose per mapping iteration and accept the correction only if it decreases that frame's loss.
Otherwise, we keep the pose unchanged and increase its damping for the next iteration.
We initialize the damping to $10^{-2}$ at the start of each mapping step.

\subsection{Learning state}
\label{sec:method:learning}

We reduce the memory required by the learning state by storing hash-grid features and their Adam moments in int8 and their gradients in int16, dequantizing them for FP32 calculations and requantizing updated values for storage.
Each grid resolution $\ell$ has one FP32 quantization scale $\sigma_\ell$, which determines the quantization resolution: the spacing between adjacent dequantized values.
We quantize an updated feature $\theta_i$ by rounding $y=\theta_i/\sigma_\ell$ to an integer $q$, and dequantize it as $\hat{\theta}_i=\sigma_\ell q$.
To avoid systematically discarding updates smaller than half the quantization resolution, we use stochastic rounding~\cite{gupta2015limited}, to allow small updates to affect the stored feature probabilistically:
\begin{equation}
  q=\lfloor y\rfloor+
  \mathbf{1}\big[U<y-\lfloor y\rfloor\big],
  \qquad U\sim\mathcal{U}[0,1),
  \label{eq:stochastic_rounding}
\end{equation}
where $\lfloor\cdot\rfloor$ denotes the floor function, $U$ is drawn uniformly from $[0,1)$, and $\mathbf{1}[\cdot]$ equals one when its condition holds and zero otherwise.

We quantize the accumulated feature gradients to int16 using a separate scale for each grid resolution.
To reduce saturation, which occurs when a gradient exceeds the representable integer range, we set this range to eight times the largest absolute gradient from the previous backward pass.
If saturation occurs, we multiply the scale by four for the next pass, following dynamic loss scaling~\cite{micikevicius2018mixed}.
We quantize Adam moments to int8 with one FP32 scale per block of 256 values in each moment array~\cite{dettmers2022optimizers}.
Positive second moments are rounded to at least the smallest positive quantized value, while exact zeros remain zero~\cite{li2023fourbit}.

Apart from these scales, the FP32 parameter and optimizer storage consists of the decoder's 624 weights and the Adam moments for its hidden-layer weights, totaling 7360 bytes.
Compared with storing the same arrays in FP32, these formats reduce hash-grid storage from 512 to \SI{128}{\kilo\byte}, gradient storage from 512 to \SI{256}{\kilo\byte}, and Adam-moment storage from 1024 to \SI{256}{\kilo\byte}.

\subsection{Keyframe storage and replacement}
\label{sec:method:replay}

We limit the keyframe buffer to 16 frames and introduce a replacement strategy to select which frames to retain when it is full.
Every fifth frame becomes a candidate keyframe $C$, retaining observations from a random \SI{5}{\percent} of its pixels, capped at 2048.
The candidate enters the keyframe buffer if not full; otherwise, it competes with stored keyframes.

For any evaluated frame $F$, we uniformly sample 256 rays, denoted by $\mathcal{R}_{256}(F)$.
At the frame's current pose, we compute the gradient $\mathbf{g}_F$ with respect to the hash-grid features $\theta_g$, without updating the map:
\begin{equation}
  \mathbf{g}_F
  = \nabla_{\theta_g}
    \mathcal{L}_{\mathrm{map}}\big(\mathcal{R}_{256}(F)\big).
  \label{eq:kf_grad}
\end{equation}

We use two properties of this gradient.
First, its magnitude $\nu(F)=\|\mathbf{g}_F\|_2$ measures how strongly the frame suggests changing the current map.
We use this magnitude as a novelty score.
Second, its direction indicates which map parameters the frame suggests changing and in which direction.
If two frames have positively aligned gradients, an update based on one also tends to reduce the other's loss~\cite{lopezpaz2017gem}.
We therefore penalize this alignment to avoid filling the buffer with frames that suggest similar updates~\cite{aljundi2019gss}.
Storing $\mathbf{g}_F$ would take \SI{256}{\kilo\byte} per keyframe in int16, so each keyframe keeps $\nu(F)$ and a count sketch $\hat{\mathbf{g}}_F\in\mathbb{R}^{n_s}$ of its gradient~\cite{charikar2004countsketch,weinberger2009feature}, with $n_s=256$ entries in FP32, so that the cosine of two sketches approximates that of the gradients.

Let $\mathcal{A}$ denote a comparison set of keyframes indexed by $J$.
We define the score $S$ using the cosine similarity ($\cos$) of the sketches:
\begin{equation}
  S(F\,|\,\mathcal{A})
  = \nu(F)\left[
    1-\max\left(0,\max_{J\in\mathcal{A}}
    \cos(\hat{\mathbf{g}}_F,\hat{\mathbf{g}}_J)\right)
  \right].
  \label{eq:kf_score}
\end{equation}
The score uses the highest positive similarity with any comparison keyframe to reduce the novelty of $F$.
If all similarities are zero or negative, the score equals $\nu(F)$.

Let $\mathcal{W}$ denote the stored keyframes.
Excluding the most recently admitted keyframe from removal, we select the keyframe $K$ with the lowest $S(K\,|\,\mathcal{W}\setminus\{K\})$.
We replace $K$ only if
$S(C\,|\,\mathcal{W}\setminus\{K\})>
S(K\,|\,\mathcal{W}\setminus\{K\})$.
Both frames are thus compared against the same remaining keyframes, excluding $K$ to prevent self-comparison.

\begin{table*}[t]
\centering
\footnotesize
\newcommand{\abl}[1]{\multicolumn{1}{@{}>{\columncolor{blue!10}[0pt][\tabcolsep]}l}{#1}}
\newcommand{\postable}{%
\begin{tabular}{@{}lcccccccccccc@{}}
\toprule
 & \multicolumn{4}{c}{Memory [MB] $\downarrow$} & \multicolumn{2}{c}{Computation $\downarrow$} & \multicolumn{6}{c}{ATE [cm] $\downarrow$} \\
\cmidrule(lr){2-5}\cmidrule(lr){6-7}\cmidrule(l){8-13}
 & \multicolumn{2}{c}{Map size} & \multicolumn{2}{c}{State} & \multicolumn{2}{c}{[GMAC/frame]} & \multicolumn{4}{c}{TUM RGB-D} & Replica & Synthetic \\
\cmidrule(lr){2-3}\cmidrule(lr){4-5}\cmidrule(lr){8-11}\cmidrule(lr){12-12}\cmidrule(l){13-13}
Method & \multicolumn{1}{c}{Min} & \multicolumn{1}{c}{Max} & \multicolumn{1}{c}{Min} & \multicolumn{1}{c}{Max} & \multicolumn{1}{c}{Min} & \multicolumn{1}{c}{Max} & \texttt{fr1/desk} & \texttt{fr2/xyz} & \texttt{fr3/office} & Median & Median & Median \\
\midrule
iMAP~\cite{sucar2021imap, zhu2022niceslam} & \multicolumn{2}{c}{0.85} & 67 & 875 & 27\,000 & 120\,000 & 5.10 & 1.91 & 6.98 & 5.10 & 4.01 & 89.38 \\
NICE-SLAM~\cite{zhu2022niceslam} & 34 & 531 & 744 & 2\,377 & 79 & 9\,100 & 9.32 & 8.34 & 3.43 & 8.34 & 1.98 & 2.19 \\
ESLAM~\cite{johari2023eslam} & 20 & 54 & 2\,989 & 16\,754 & 16 & 790 & 2.50 & \textbf{1.10} & 2.79 & 2.50 & 0.52 & \textbf{1.34} \\
Point-SLAM~\cite{sandstroem2023pointslam} & 14 & 82 & 196 & 3\,008 & 800 & 2\,600 & 2.71 & 1.30 & 3.71 & 2.71 & 0.49 & 1.88 \\
SplaTAM~\cite{keetha2024splatam} & 37 & 308 & 740 & 6\,237 & 510 & 1\,600 & \textbf{1.91} & 1.55 & \textbf{2.78} & \textbf{1.91} & \textbf{0.38} & 1.43 \\
Co-SLAM~\cite{wang2023coslam} & 6.2 & 6.6 & 71 & 463 & 11 & 30 & 2.90 & 1.84 & 2.92 & 2.84 & 0.93 & 1.96 \\
\midrule
\abl{Co-SLAM-256R} & 6.2 & 6.6 & 71 & 463 & 2.3 & 6.1 & 3.04 & 2.12 & 3.00 & 2.92 & 1.53 & 2.00 \\
\abl{Co-SLAM-16K, FIFO} & 6.2 & 6.6 & 31 & 43 & 2.3 & 6.1 & 3.15 & 2.20 & 4.27 & 3.15 & 1.47 & 2.08 \\
\abl{Co-SLAM-16K, random} & 6.2 & 6.6 & 31 & 43 & 2.3 & 6.1 & 3.22 & 2.12 & 3.55 & 3.04 & 1.58 & 2.16 \\
\abl{Co-SLAM-int8, random} & \multicolumn{2}{c}{\textbf{0.125}} & \textbf{1.00} & \textbf{1.04} & 0.17 & 0.22 & 3.66 & 2.32 & 5.85 & 3.66 & 2.10 & 3.49 \\
\midrule
\abl{\sysname, FIFO} & \multicolumn{2}{c}{\textbf{0.125}} & \textbf{1.00} & \textbf{1.04} & \textbf{0.055} & \textbf{0.062} & 2.98 & 1.82 & 3.78 & 2.98 & 2.16 & 3.75 \\
\abl{\sysname, random} & \multicolumn{2}{c}{\textbf{0.125}} & \textbf{1.00} & \textbf{1.04} & \textbf{0.055} & \textbf{0.062} & 3.21 & 1.96 & 3.11 & 2.99 & 2.40 & 3.38 \\
\abl{\sysname, uniform} & \multicolumn{2}{c}{\textbf{0.125}} & 1.02 & 1.06 & 0.061 & 0.070 & 3.52 & 2.02 & 4.30 & 3.49 & 2.51 & 3.54 \\
\midrule
\rowcolor{gray!15}
\multicolumn{1}{@{}>{\columncolor{gray!15}[0pt][\tabcolsep]}l}{\sysname (Ours)} & \multicolumn{2}{c}{\textbf{0.125}} & 1.02 & 1.06 & 0.063 & 0.072 & 3.24 & 1.87 & 2.84 & 2.83 & 2.18 & \multicolumn{1}{>{\columncolor{gray!15}[\tabcolsep][0pt]}c@{}}{3.12} \\
\bottomrule
\end{tabular}}%
\setlength{\tabcolsep}{0pt}%
\settowidth{\dimen0}{\postable}%
\setlength{\tabcolsep}{\dimexpr(\textwidth-\dimen0)/24\relax}%
\postable
\caption{
ATE, memory, and \si{\mac/\frame} across three datasets. Best per column in \textbf{bold}; \sysname in gray, ablation studies in blue.
}
\label{tab:position}
\end{table*}

\section{Results}
We evaluate \sysname on scenes used in Co-SLAM~\cite{wang2023coslam}: three TUM RGB-D sequences~\cite{sturm2012tum}, eight \textit{Replica} scenes~\cite{straub2019replica}, and seven \textit{Synthetic} scenes~\cite{azinovic2022neural}, using seven random seeds per sequence.
We compare against iMAP~\cite{sucar2021imap}, NICE-SLAM~\cite{zhu2022niceslam}, ESLAM~\cite{johari2023eslam}, Point-SLAM~\cite{sandstroem2023pointslam}, SplaTAM~\cite{keetha2024splatam}, and Co-SLAM~\cite{wang2023coslam}.
\sysname processes frames downsampled to $224\times164$, $300\times170$, and $213\times160$ pixels for TUM RGB-D, Replica, and Synthetic, respectively.
The supplementary material reports per-scene results, configurations, reconstruction renderings, memory allocation, and power profiling of \sysname on GAP9.

Following Co-SLAM's~\cite{wang2023coslam}, we measure tracking performance using ATE, i.e., the root-mean-square distance between estimated and ground-truth camera positions after rotation and translation alignment without scale adjustment~\cite{umeyama1991least}.
We measure mapping performance using accuracy (Acc.), i.e., the mean distance from reconstructed points to their nearest ground-truth points; completion (Comp.), i.e., the mean distance from ground-truth points to their nearest reconstructed points; and completion ratio (C.R.), i.e., the percentage of ground-truth points within \SI{5}{\centi\metre} of the reconstruction.
Lower ATE, Acc., and Comp. and higher C.R. indicate better performance.
We evaluate these mapping metrics on \textit{Replica} and \textit{Synthetic} only, as TUM RGB-D does not provide ground-truth meshes.

\subsection{Tracking and mapping performance}
\label{sec:results:tracking_mapping}

\Cref{tab:position} reports ATE, learning state memory, and the number of \si{\mac} per frame required for tracking and mapping.
On TUM RGB-D, \sysname achieves a median ATE of \SI{2.83}{\centi\metre}, outperforming iMAP (\SI{5.10}{\centi\metre}) and NICE-SLAM (\SI{8.34}{\centi\metre}) while closely matching Co-SLAM (\SI{2.84}{\centi\metre}).
\sysname's ATE is \SIrange{0.12}{0.92}{\centi\metre} higher than those of Point-SLAM, ESLAM, and SplaTAM.
On Replica and Synthetic, \sysname achieves median ATEs of \SI{2.18}{\centi\metre} and \SI{3.12}{\centi\metre}, respectively, \SI{1.25}{\centi\metre} and \SI{1.16}{\centi\metre} higher than Co-SLAM.

\Cref{tab:recon} reports reconstruction quality across seven seeds per scene, where Co-SLAM is re-evaluated by us.
On Replica, \sysname achieves Acc.\ and Comp.\ of \SI{2.69}{\centi\metre} and \SI{2.75}{\centi\metre}, with a C.R.\ of \SI{91.8}{\percent}.
On Synthetic, the corresponding values are \SI{4.60}{\centi\metre}, \SI{4.43}{\centi\metre}, and \SI{73.8}{\percent}.
Compared with Co-SLAM, Comp.\ increases only by \SI{0.52}{\centi\metre} on Replica and \SI{2.29}{\centi\metre} on Synthetic, while C.R.\ worsens by 5.7 and 22.6 percentage points, respectively.

Overall, \sysname increases median ATE by at most \SI{1.25}{\centi\metre} and Acc.\ by \SIrange{0.33}{1.88}{\centi\metre} relative to Co-SLAM, while requiring only \SIrange{1.02}{1.06}{\mega\byte} and \SIrange{0.063}{0.072}{\giga\mac/\frame}.
These requirements correspond to reductions of 70--437$\times$ in learning state memory and 175--417$\times$ in computation compared with Co-SLAM.
Comparing the reported minimum requirements for each method, \sysname reduces memory by 66--2,930$\times$ and computation by 175--429,000$\times$ relative to the other algorithms~\cite{sucar2021imap,zhu2022niceslam,johari2023eslam,sandstroem2023pointslam,keetha2024splatam,wang2023coslam}.

\begin{table}[t]
\centering
\footnotesize
\setlength{\tabcolsep}{2.2pt}
\IfFileExists{tables/recon_comparison.tex}{\begin{tabular}{@{}lrrrrrr@{}}
\toprule
 & \multicolumn{3}{c}{Replica} & \multicolumn{3}{c}{Synthetic} \\
\cmidrule(lr){2-4}\cmidrule(l){5-7}
Configuration & Acc.$\downarrow$ & Comp.$\downarrow$ & C.R.$\uparrow$ & Acc.$\downarrow$ & Comp.$\downarrow$ & C.R.$\uparrow$ \\
 & [cm] & [cm] & [\%] & [cm] & [cm] & [\%] \\
\midrule
Co-SLAM~\cite{wang2023coslam} & 2.36 & 2.23 & \textbf{97.5} & 2.72 & 2.14 & \textbf{96.4} \\
\midrule
\cellcolor{blue!10}Co-SLAM-256R & 2.42 & 2.34 & 95.3 & 2.87 & 2.29 & 94.2 \\
\cellcolor{blue!10}Co-SLAM-16K, FIFO & 2.33 & 2.27 & 95.7 & 2.80 & 3.22 & 83.7 \\
\cellcolor{blue!10}Co-SLAM-16K, random & \textbf{2.13} & \textbf{2.05} & \textbf{97.5} & \textbf{2.71} & \textbf{2.07} & 95.0 \\
\cellcolor{blue!10}Co-SLAM-int8, random & 3.44 & 4.15 & 80.3 & 5.22 & 6.10 & 58.7 \\
\midrule
\cellcolor{blue!10}\sysname, FIFO & 3.29 & 3.89 & 82.6 & 6.75 & 5.91 & 61.0 \\
\cellcolor{blue!10}\sysname, random & 2.66 & 2.77 & 91.2 & 4.99 & 4.49 & 73.7 \\
\cellcolor{blue!10}\sysname, uniform & 2.85 & 3.10 & 88.9 & 4.83 & 4.91 & 71.7 \\
\midrule
\rowcolor{gray!15}
\multicolumn{1}{@{}>{\columncolor{gray!15}[0pt][\tabcolsep]}l}{\sysname (Ours)} & 2.69 & 2.75 & 91.8 & 4.60 & 4.43 & \multicolumn{1}{>{\columncolor{gray!15}[\tabcolsep][0pt]}r@{}}{73.8} \\
\bottomrule
\end{tabular}

}{}
\caption{
Mapping results. Best per column in \textbf{bold},  \sysname in gray, ablation studies in blue.
}
\label{tab:recon}
\end{table}

\subsection{\sysname on GAP9}
\label{sec:results:device}

\textbf{Memory.} On GAP9, the learning state occupies \SI{1043}{\kilo\byte} on TUM RGB-D, \SI{1086}{\kilo\byte} on Replica, and \SI{1016}{\kilo\byte} on Synthetic.
Only keyframe storage varies across datasets, as it depends on the input image resolution.
L2 stores \SI{396}{\kilo\byte} of the learning state: the int8 hash grid, its int16 gradients, the decoder state, and the quantization scales.
The largest temporary computation buffers occupy a further \SI{495}{\kilo\byte}: \SI{152}{\kilo\byte} for Adam updates and back-propagation, \SI{128}{\kilo\byte} for the hash-grid features and derivatives that the cluster cores compute in parallel, and \SI{215}{\kilo\byte} for pixel sampling.
Code and static data require another \SI{637}{\kilo\byte}, leaving only \SI{8.4}{\kilo\byte} free in L2.
External DRAM memory stores the remaining learning state, i.e., the int8 Adam moments and keyframes, together with input frames, relevance-based pixel sampling maps, and temporary tensors required for mapping.
These allocations occupy at most \SI{2.7}{\mega\byte} of external memory.

\textbf{Inference.} GAP9 executes \sysname with an average throughput of \SI{1.91}{\frame\per\second}.
Frames requiring only tracking take \SI{164}{\milli\second}, while frames that also perform mapping take \SI{1.9}{\second}, including six mapping iterations of \SI{242}{\milli\second} each.
Average power consumption is \SI{56.1}{\milli\watt}, including external memory and flash, and average energy consumption is \SI{29.6}{\milli\joule} per input frame.
Frames that include mapping account for \SI{71}{\percent} of total energy consumption.

\subsection{Ablation studies}
\label{sec:results:design}

Throughout these results, we compare methods run by run: for every sequence and seed, we check which method reaches the lower ATE.
Out of the $n$ runs that differ, let $m$ be the number of runs won by the method that wins fewer.
If both methods were equally good, each run would favor either one with probability one half, and the probability that one of the two methods wins at most $m$ runs is
\begin{equation}
p=\frac{2}{2^{n}}\sum_{j=0}^{m}\binom{n}{j}.
\end{equation}
We call a difference significant when $p<0.01$, which on the 21 TUM RGB-D runs requires $m\leq4$.

\textbf{Resource reductions, keyframe replacement, and ray sampling.}
\Cref{tab:position,tab:recon} progressively apply \sysname's design choices to Co-SLAM.
Co-SLAM-256R uses 256 rays for tracking and mapping, reducing computation to \SIrange{2.3}{6.1}{\giga\mac/\frame}.
Co-SLAM-16K additionally retains at most 16 keyframes with first-in, first-out (FIFO) or random replacement, reducing memory to \SIrange{31}{43}{\mega\byte}.
However, FIFO lowers Synthetic C.R.\ from \SI{94.2}{\percent} to \SI{83.7}{\percent}.
Co-SLAM-int8 further adopts our geometry-only map, input resolutions, and quantized learning state, while retaining Co-SLAM's uniform sampling, rendered-depth tracking with Adam, joint optimization, and random replacement.
Despite a similar memory footprint, it requires roughly three times \sysname's computation.
Compared with this variant, \sysname lowers median ATE by \SI{0.83}{\centi\metre} on TUM RGB-D and \SI{0.37}{\centi\metre} on Synthetic; the Replica difference is not statistically significant.

Next, we isolate keyframe replacement (\numberincircle{5}, \cref{sec:method:replay}) by comparing \sysname with its FIFO and random variants.
Our policy reduces median ATE by \SIrange{0.15}{0.63}{\centi\metre} and reconstruction Acc.\ by \SIrange{0.39}{2.15}{\centi\metre} on all datasets.
The exceptions are Replica ATE with FIFO and Acc.\ with random replacement are on par with \sysname.
Finally, replacing relevance-based sampling (\numberincircle{1}, \cref{sec:method:sampling}) with uniform sampling worsens median ATE on TUM RGB-D and Synthetic; the Replica ATE difference is not statistically significant ($p=0.02$).
Uniform sampling also lowers Replica C.R.\ from \SI{91.8}{\percent} to \SI{88.9}{\percent} and produces one divergent run out of 126, while saving only \SI{0.002}{\giga\mac/\frame}, approximately \SI{3}{\percent} of computation.
Together, these results show that reducing Co-SLAM's memory footprint does not achieve \sysname's computation-accuracy trade-off, while our keyframe replacement and relevance-based sampling generally improve tracking and reconstruction at little additional cost.

\begin{figure}[t]
\centering
\includegraphics[width=\columnwidth]{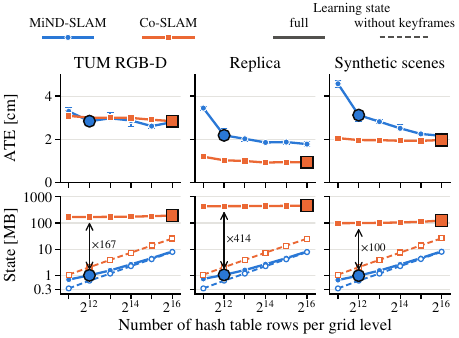}
\caption{ATE and learning state versus hash-grid size for \sysname and Co-SLAM. Large markers indicate the default sizes.}
\label{fig:hashsize}
\end{figure}

\textbf{Hash grid size \& learning state precision.}
\Cref{fig:hashsize} compares \sysname and Co-SLAM in terms of median ATE over seven seeds per sequence, with \SI{95}{\percent} intervals (top), and learning state memory with and without stored keyframes (bottom).
For \sysname, we select $2^{12}$ entries per grid resolution as the knee point of the accuracy-memory trade-off: reducing the grid to $2^{11}$ entries increases median ATE across all runs by \SI{1.03}{\centi\metre}, while increasing it to $2^{16}$ entries improves median ATE by only \SI{0.72}{\centi\metre}, while increasing learning state memory from \SI{1.0}{\mega\byte} to \SI{8.3}{\mega\byte}.
Co-SLAM's ATE varies little with grid capacity, and its total memory remains nearly constant because keyframe storage dominates.
At $2^{12}$ entries, Co-SLAM requires 100--414$\times$ as much learning state memory as \sysname.

Using FP32 features and gradients improves median ATE by only \SI{0.05}{\centi\metre} while requiring an additional \SI{640}{\kilo\byte} of L2 memory compared to int8 features; FP32 Adam moments provide no ATE improvement.
Conversely, int4 features increase median ATE by \SI{0.49}{\centi\metre}.

\textbf{Tracking optimizer and SDF queries.}
We evaluate three choices of our tracker (\numberincircle{2}, \cref{sec:method:tracking}), keeping the rest of \sysname fixed: the optimizer, the number of SDF queries per ray, and querying the SDF directly instead of rendering depth.
First, we replace LM with Adam, which Co-SLAM uses for tracking, with learning rate and number of iterations selected on held-out seeds (supplementary material).
With 10 iterations, Adam worsens median ATE by \SIrange{1.55}{5.00}{\centi\metre} across the three datasets.
With 20 iterations, it requires approximately twice as many SDF evaluations as \sysname and worsens median ATE by \SI{0.44}{\centi\metre} on TUM RGB-D and \SI{0.61}{\centi\metre} on Synthetic; the Replica difference is not statistically significant.

Second, we retain LM but reduce the SDF queries per ray from three to one.
On Synthetic, 13 of 49 runs exceed \SI{10}{\centi\metre} ATE, compared with 2 for \sysname, and eight runs diverge.
Median ATE also worsens by \SI{0.18}{\centi\metre} on TUM RGB-D; the Replica difference is not statistically significant.
Third, we replace our tracker with rendered-depth tracking and 20 Adam iterations, following Co-SLAM's approach.
This variant requires 14$\times$ as many SDF evaluations as \sysname, yet worsens ATE in 53 of 56 Replica runs and 34 of 49 Synthetic runs.
Together, these results support LM for accurate pose refinement with fewer SDF evaluations and three direct SDF queries per ray for robust tracking without rendering.

\textbf{Alternated map and pose optimization.}
We first evaluate the benefit of alternating map updates with LM pose refinement (\numberincircle{3}, \cref{sec:method:mapping}).
Removing pose refinement increases median ATE by \SIrange{0.79}{1.19}{\centi\metre} across the three datasets and raises the number of runs exceeding \SI{10}{\centi\metre} ATE from 2 to 11.
Refining only the current frame's pose after the final map update increases median ATE by \SIrange{0.50}{1.00}{\centi\metre}, with eight runs exceeding \SI{10}{\centi\metre}.

Next, we vary the number of mapping iterations using the same seven seeds per scene.
Reducing iterations from six to four yields median ATE increases of \SI{0.40}{\centi\metre}, \SI{0.36}{\centi\metre}, and \SI{0.53}{\centi\metre} on TUM RGB-D, Replica, and Synthetic, respectively.
Increasing to twelve yields median improvements of \SI{0.43}{\centi\metre} on Replica and \SI{0.21}{\centi\metre} on Synthetic, with no improvement on TUM RGB-D.
Finally, replacing our six alternating iterations with 20 joint Adam iterations, following Co-SLAM~\cite{wang2023coslam}, improves TUM RGB-D ATE by \SIrange{0.36}{0.74}{\centi\metre} but triples mapping latency on GAP9.
Together, these results support the choice of six alternating tracking and mapping iterations to balance tracking accuracy and latency.

\section{Conclusion} \label{sec:conclusion}

Dense neural SLAM has so far been possible only on GPUs or custom processors.
We presented \sysname, which performs SLAM online aboard the GAP9 MCU with about \SI{1}{\mega\byte} of state, 100 to 400 times less than Co-SLAM.
It reaches a median ATE of 2.83, 2.18, and \SI{3.12}{\centi\metre} on TUM RGB-D, Replica, and the Synthetic scenes, iso-ATE w.r.t. Co-SLAM on TUM RGB-D and 1.16 to \SI{1.25}{\centi\metre} higher on the other two, and processes \SI{1.9}{\frame\per\second} within \SI{56.1}{\milli\watt}, or \SI{29.6}{\milli\joule} per frame.
To the best of our knowledge, \sysname is the first dense neural SLAM system that tracks the camera and learns its map online aboard an ULP MCU.

\newpage

\section*{LLM Usage Statement}
We used LLM-based tools (OpenAI ChatGPT, Anthropic Claude) to assist the authors in editing and refining author-produced content: the text of the paper, the related work and citations, the code, the experiments and the analysis of their results, and the figures. No LLM or AI tool was used for data creation or annotation, or to generate research ideas, hypotheses, claims, or conclusions. The authors take full responsibility for all submitted content.

{
    \small
    \bibliographystyle{ieeenat_fullname}
    \bibliography{main}
}

\clearpage
\maketitlesupplementary

\setcounter{section}{0}
\renewcommand{\thesection}{\Alph{section}}
\definecolor{abbetter}{HTML}{2A78D6}
\definecolor{abworse}{HTML}{EB6834}
\definecolor{abgrey}{HTML}{9A9893}
\definecolor{abref}{HTML}{F1F0EC}

\section{Implementation details}

This section provides additional implementation details for \sysname, complementing the method described in \Cref{sec:method} and illustrated in \Cref{fig:mind-slam}.
We detail the map's hash-grid parameters and provide the derivation formulas for the Jacobian used for backpropagation-free tracking.

\subsection{Map parameters} \label{sec:supp:map_arch}

\paragraph{Overview.}
As shown in \Cref{fig:mind-slam}, the hash grid has eight levels, i.e., 3D grids of increasing resolution, and the vertices of every level are mapped to a table of $2^{12}$ rows with four int8 features per row, i.e., $8\times2^{12}\times4=131072$ features stored in \SI{128}{\kilo\byte}, plus one FP32 scale per level.
To evaluate the map at a query point $\mathbf x$, i.e., a 3D point at which we need the SDF value, every level interpolates trilinearly the features of the eight vertices surrounding the point, i.e., the corners of the grid cell that contains it (\Cref{sec:background:coslam}), which gives four features per level and 32 in total.
The one-blob encoding uses two bins per coordinate, instead of 16 in Co-SLAM, and thus adds six inputs to the 32 hash-grid features.
The decoder is an MLP with these 38 inputs, one hidden layer of 16 ReLU units, one output, and no biases, and it maps the 38 inputs to the SDF value $s(\mathbf x)$, expressed in units of the truncation distance $\tau$.
The map stores only geometrical information, i.e., it has no color decoder and no color features.

\paragraph{Scene bounds and normalization.}
The hash grid covers the axis-aligned scene bound $[\mathbf{b}^{\mathrm{lo}},\mathbf{b}^{\mathrm{hi}}]$ of Co-SLAM's configuration of each sequence~\cite{wang2023coslam}, in the world frame.
\Cref{tab:supp:map_levels} lists the boundaries.
A point $\mathbf{x}$ is normalized independently along each axis as $\bar{x}_d=(x_d-b_d^{\mathrm{lo}})/E_d$, where $d$ is the axis and $E_d=b_d^{\mathrm{hi}}-b_d^{\mathrm{lo}}$.
After this normalization, every point inside the scene boundaries has coordinates in $[0,1]^3$.
The same normalized coordinates are used for the hash-grid and one-blob encodings.
Each grid level uses the same resolution along all three axes, resulting in different cell sizes in world coordinates depending on the scene dimensions.
For points outside the scene bounds, the hash-grid features are set to zero and not updated by gradient backpropagation.

\begin{table}[t]
\centering\footnotesize\setlength{\tabcolsep}{0.4pt}
\begin{tabular}{@{}lcccccc@{}}
\toprule
\multirow{3}{*}{Sequence} & \multicolumn{3}{c}{Scene bound [m]} & \multicolumn{2}{c}{Vertices per axis} & \multirow{3}{*}{$\beta$} \\
\cmidrule(lr){2-4}\cmidrule(lr){5-6}
 & $x$ & $y$ & $z$ & $\ell=1$ & $\ell=7$ & \\
\midrule
\multicolumn{7}{@{}l}{\textit{TUM RGB-D, finest cell $v=\SI{2}{\centi\metre}$}} \\
\quad \texttt{fr1/desk} & $[-3.5,3.0]$ & $[-3.0,3.0]$ & $[-3.0,3.0]$ & 25 & 326 & 1.54 \\
\quad \texttt{fr2/xyz} & $[-0.5,8.0]$ & $[-3.5,3.0]$ & $[-0.3,3.0]$ & 26 & 426 & 1.60 \\
\quad \texttt{fr3/office} & $[-6.0,6.0]$ & $[-5.0,6.0]$ & $[-1.0,3.0]$ & 27 & 600 & 1.68 \\
\midrule
\multicolumn{7}{@{}l}{\textit{Replica, finest cell $v=\SI{2}{\centi\metre}$}} \\
\quad office0 & $[-3.0,3.0]$ & $[-4.0,2.5]$ & $[-2.0,2.5]$ & 25 & 326 & 1.54 \\
\quad office1 & $[-2.0,3.2]$ & $[-1.7,2.7]$ & $[-1.2,2.0]$ & 24 & 261 & 1.49 \\
\quad office2 & $[-3.6,3.2]$ & $[-3.0,5.5]$ & $[-1.4,1.7]$ & 26 & 426 & 1.60 \\
\quad office3 & $[-5.3,3.7]$ & $[-6.1,3.4]$ & $[-1.4,2.0]$ & 26 & 476 & 1.62 \\
\quad office4 & $[-1.4,5.5]$ & $[-2.5,4.4]$ & $[-1.4,1.8]$ & 25 & 346 & 1.55 \\
\quad room0 & $[-1.0,7.0]$ & $[-1.3,3.7]$ & $[-1.7,1.4]$ & 26 & 400 & 1.58 \\
\quad room1 & $[-5.6,1.4]$ & $[-3.2,2.8]$ & $[-1.6,1.8]$ & 25 & 351 & 1.55 \\
\quad room2 & $[-1.0,6.1]$ & $[-3.4,1.9]$ & $[-3.1,0.8]$ & 25 & 355 & 1.56 \\
\midrule
\multicolumn{7}{@{}l}{\textit{Synthetic, finest cell $v=\SI{1}{\centi\metre}$}} \\
\quad Breakfast & $[-2.4,2.0]$ & $[-0.6,2.9]$ & $[-1.8,3.1]$ & 27 & 490 & 1.63 \\
\quad Kitchen & $[-5.7,3.8]$ & $[-0.2,3.3]$ & $[-6.6,3.6]$ & 29 & 1020 & 1.81 \\
\quad Green & $[-2.6,5.6]$ & $[-0.3,3.0]$ & $[0.2,5.1]$ & 29 & 821 & 1.75 \\
\quad Grey-white & $[-0.7,5.4]$ & $[-0.2,3.1]$ & $[-3.9,0.8]$ & 27 & 610 & 1.68 \\
\quad Morning & $[-1.5,2.2]$ & $[-0.3,2.2]$ & $[-2.3,1.9]$ & 26 & 420 & 1.59 \\
\quad Thin & $[-2.5,1.1]$ & $[-0.3,1.1]$ & $[0.1,3.9]$ & 26 & 380 & 1.57 \\
\quad White & $[-2.6,3.2]$ & $[-0.4,3.6]$ & $[0.5,8.3]$ & 28 & 780 & 1.74 \\
\bottomrule
\end{tabular}

\caption{Hash-grid levels of every sequence in each of the three datasets: scene boundaries of the configuration, vertices per axis of level 1, the coarsest hashed level, and of level 7, the finest level, and growth factor $\beta$ between levels. On every sequence, level 0 has 16 vertices per axis and is the only level stored densely.}
\label{tab:supp:map_levels}
\end{table}

\paragraph{Level resolutions.}
Following Co-SLAM~\cite{wang2023coslam}, each level
$\ell\in\{0,\dots,7\}$ has $\lceil16\beta^\ell-1\rceil+1$ vertices per axis, where $\beta=(N/16)^{1/7}$, $N=\lfloor\max_dE_d/v\rfloor$, and $v$ is the finest cell size.
$v$ is \SI{2}{\centi\meter} on TUM RGB-D and Replica and \SI{1}{\centi\meter} on the Synthetic, as in Co-SLAM.
Since $v$ is fixed, the resolutions of the levels depend on the size of the dataset's scene: over the 18 scenes, the finest level has 261 to 1020 vertices per axis, and $\beta$ ranges from 1.49 to 1.81 (\Cref{tab:supp:map_levels}).
With $2^{12}$ entries per level, only the coarsest level, with $16^3=2^{12}$ vertices, is stored densely; every finer level has more vertices than entries, so that several vertices share each entry through the hash, and larger scenes increase the number of vertices per entry.

\subsection{Backpropagation-free tracking} \label{sec:supp:tracking_impl}

This subsection details the pose parametrization and initialization strategy, followed by the derivation of the Jacobian matrices used by the LM optimizer introduced in \Cref{sec:method:tracking}.

\paragraph{Pose parametrization.}
We represent the camera-to-world pose as $\boldsymbol\xi=(\boldsymbol\omega,\mathbf t)\in\mathbb R^6$, where $\boldsymbol\omega$ is the axis-angle rotation vector and $\mathbf t$ is the translation.
The rotation matrix $\mathbf R(\boldsymbol\omega)$ is obtained from Rodrigues' formula:
\begin{equation}
  \mathbf R
  =\mathbf I+\sin\vartheta\,K
  +(1-\cos\vartheta)K^2,
\end{equation}
where $\vartheta=\|\boldsymbol\omega\|$, $K=[\boldsymbol\omega/\vartheta]_\times$, and $[\cdot]_\times$ represents the skew-symmetric cross-product matrix.
For a pixel $u=(u_x,u_y)$, the viewing ray in camera coordinates is $\mathbf k_u=((u_x-c_x)/f_x,\,-(u_y-c_y)/f_y,\,-1)^\top$, where $(f_x,f_y,c_x,c_y)$ are the camera intrinsics.
A point at depth $z$ along this ray is transformed to world coordinates as $\mathbf x=\mathbf R(\boldsymbol\omega)\,z\,\mathbf k_u+\mathbf t$.
We initialize the first frame with its ground-truth pose and the second frame with the estimated pose of the first frame.
For each following frame $i$, we use the constant-velocity prediction $T_i=(T_{i-1}T_{i-2}^{-1})\,T_{i-1}$, where $T_{i-1}$ and $T_{i-2}$ are the latest estimated camera-to-world poses, including refinements performed during mapping.

\paragraph{Jacobian derivation.}
For the $i$-th query point of \Cref{eq:track_loss}, we define the residual $r_i=s(\mathbf x_i)-\eta_i$ as the difference between the SDF value predicted by the map at that point and its target, so that $\mathcal L_{\mathrm{track}}=\frac1M\sum_{i=1}^{M}r_i^2$.
The point lies at depth $z_i$ along the ray $\mathbf k_{u_i}$ of its pixel $u_i$, at the world position $\mathbf x_i=\mathbf R(\boldsymbol\omega)\,z_i\,\mathbf k_{u_i}+\mathbf t$.
Since the map remains fixed during tracking, i.e., pose estimation, the residual depends on the pose only through the query point $\mathbf x_i$.
Denoting the spatial SDF gradient at this point by $\mathbf g_i=\nabla_{\mathbf x}s(\mathbf x_i)$, the chain rule gives the derivatives with respect to translation and rotation~\cite{bylow2013sdf,huang2021difusion,pan2024pinslam}:
\begin{equation}
  \frac{\partial r_i}{\partial\mathbf t}=\mathbf g_i^\top,\qquad
  \frac{\partial r_i}{\partial\omega_m}=\mathbf g_i^\top\,\frac{\partial\mathbf R}{\partial\omega_m}\,z_i\,\mathbf k_{u_i},\quad m=1,2,3,
  \label{eq:supp:track_jacobian}
\end{equation}
The rotation derivative is computed as:
\begin{equation}
  \frac{\partial\mathbf R}{\partial\omega_m}=\frac{\omega_m[\boldsymbol\omega]_\times+\big[\boldsymbol\omega\times(I-\mathbf R)\,\mathbf e_m\big]_\times}{\vartheta^2}\,\mathbf R,
  \label{eq:supp:rodrigues}
\end{equation}
where $\mathbf e_m$ is the $m$-th unit vector.
Together, these derivatives form the residual Jacobian $\mathbf J\in\mathbb R^{M\times6}$ used by the LM optimizer.
For $\vartheta=0$, we use the limiting values $\mathbf R=\mathbf I$ and $\partial\mathbf R/\partial\omega_m=[\mathbf e_m]_\times$, avoiding division by zero.

\section{Detailed tracking and mapping results} \label{sec:supp:perscene}

This section details the results of the paper (\Cref{tab:position}, \Cref{tab:recon}) with per-sequence results across seven random seeds for each of the 18 scenes.
We report the variability across runs and highlight challenging scenes, alongside trajectory and reconstruction visualizations obtained with seed 42.

\begin{figure*}[p]
\centering
\includegraphics[width=\linewidth]{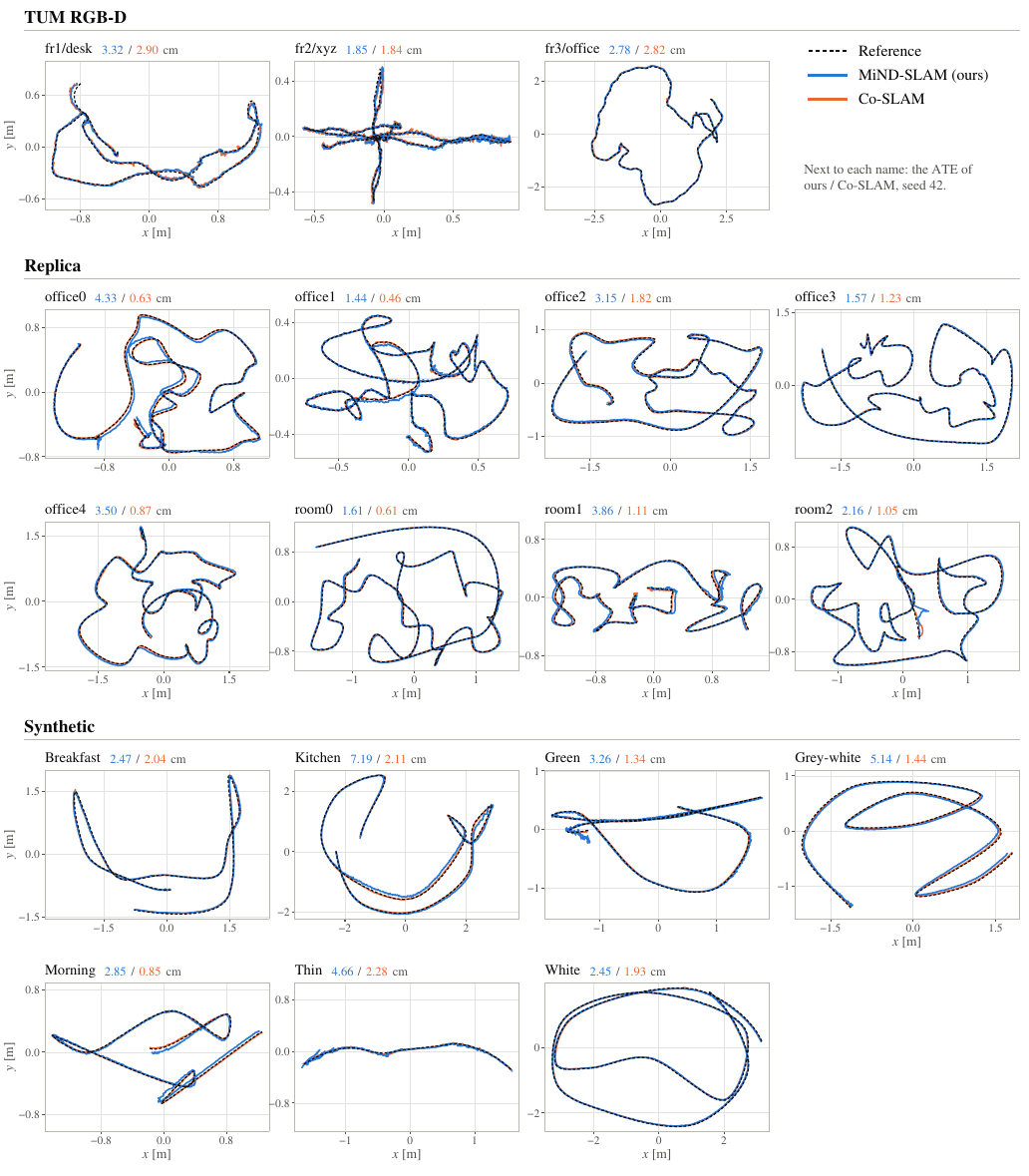}
\caption{Trajectories of seed 42 on the 18 scenes, split by dataset. Next to each name, we report the ATE of this seed for \sysname and Co-SLAM.}
\label{fig:trajectories_tum}
\end{figure*}

\paragraph{Trajectory error.}
\Cref{tab:supp:accuracy_per_seed} reports the ATE of \sysname for every sequence in the datasets and seed.
The medians, highlighted in bold, are those reported in \Cref{tab:position}.
The largest errors occur on Kitchen, with a median of \SI{7.48}{\centi\meter}, where two runs above \SI{10}{\centi\meter} reach 10.56 and \SI{11.73}{\centi\meter}, with the seeds 999 and 7.
\Cref{fig:trajectories_tum} compares the estimated trajectories of \sysname against Co-SLAM for seed 42 across all 18 scenes.

\begin{table}[t]
\centering
\footnotesize
\setlength{\tabcolsep}{2.8pt}
\begin{tabular}{@{}lcccccccc@{}}
\toprule
\multirow{3}{*}{ATE [\SI{}{\centi\meter}]}  & \multicolumn{7}{c}{Seed} & \multirow{3}{*}{Median} \\
\cmidrule(lr){2-8}
 & 7 & 42 & 123 & 555 & 999 & 1337 & 2024 & \\
\midrule
\multicolumn{9}{@{}l}{\textit{TUM RGB-D}} \\
\quad \texttt{fr1/desk} & 2.83 & 3.32 & 3.24 & 3.08 & 3.02 & 3.34 & 3.32 & 3.24 \\
\quad \texttt{fr2/xyz} & 1.86 & 1.85 & 1.96 & 1.86 & 1.96 & 1.87 & 1.89 & 1.87 \\
\quad \texttt{fr3/office} & 3.23 & 2.78 & 2.73 & 2.84 & 2.72 & 2.88 & 3.11 & 2.84 \\
\cmidrule(l){2-9}
\quad Median & 2.83 & 2.78 & 2.73 & 2.84 & 2.72 & 2.88 & 3.11 & \textbf{2.83} \\
\midrule
\multicolumn{9}{@{}l}{\textit{Replica}} \\
\quad office0 & 3.04 & 4.33 & 3.32 & 3.22 & 3.80 & 3.07 & 2.73 & 3.22 \\
\quad office1 & 2.77 & 1.44 & 1.59 & 1.57 & 1.90 & 2.04 & 1.74 & 1.74 \\
\quad office2 & 2.64 & 3.15 & 2.52 & 2.17 & 2.17 & 2.52 & 2.53 & 2.52 \\
\quad office3 & 2.17 & 1.57 & 1.57 & 1.48 & 1.85 & 1.64 & 1.87 & 1.64 \\
\quad office4 & 2.49 & 3.50 & 3.03 & 3.10 & 2.47 & 2.30 & 2.54 & 2.54 \\
\quad room0 & 1.76 & 1.61 & 1.26 & 1.40 & 1.53 & 1.42 & 1.52 & 1.52 \\
\quad room1 & 3.59 & 3.86 & 3.17 & 3.60 & 3.49 & 4.28 & 3.79 & 3.60 \\
\quad room2 & 1.95 & 2.16 & 1.86 & 1.76 & 2.18 & 2.08 & 2.18 & 2.08 \\
\cmidrule(l){2-9}
\quad Median & 2.57 & 2.65 & 2.19 & 1.96 & 2.18 & 2.19 & 2.35 & \textbf{2.18} \\
\midrule
\multicolumn{9}{@{}l}{\textit{Synthetic}} \\
\quad Breakfast & 2.69 & 2.47 & 2.50 & 2.57 & 2.66 & 2.37 & 2.64 & 2.57 \\
\quad Kitchen & 11.73 & 7.19 & 5.19 & 7.48 & 10.56 & 5.90 & 7.92 & 7.48 \\
\quad Green & 2.67 & 3.26 & 2.12 & 3.12 & 2.11 & 4.21 & 2.46 & 2.67 \\
\quad Grey-white & 4.06 & 5.14 & 4.09 & 3.88 & 4.27 & 3.86 & 4.19 & 4.09 \\
\quad Morning & 3.08 & 2.85 & 2.47 & 3.22 & 3.01 & 3.05 & 2.81 & 3.01 \\
\quad Thin & 5.56 & 4.66 & 5.36 & 4.02 & 5.79 & 5.58 & 6.46 & 5.56 \\
\quad White & 2.51 & 2.45 & 2.21 & 2.64 & 2.60 & 2.42 & 2.60 & 2.51 \\
\cmidrule(l){2-9}
\quad Median & 3.08 & 3.26 & 2.50 & 3.22 & 3.01 & 3.86 & 2.81 & \textbf{3.12} \\
\bottomrule
\end{tabular}

\caption{\sysname's ATE for each seed and sequence. Median values are reported per seed and per sequence. Median values in bold are those used in \Cref{tab:position}.}
\label{tab:supp:accuracy_per_seed}
\end{table}

\begin{table}[t]
\centering
\footnotesize
\setlength{\tabcolsep}{4.8pt}
\begin{tabular}{@{}lcccccccc@{}}
\toprule
\multirow{3}{*}{Scene} & \multicolumn{7}{c}{Seed} & \multirow{3}{*}{Median} \\
\cmidrule(lr){2-8}
 & 7 & 42 & 123 & 555 & 999 & 1337 & 2024 & \\
\midrule
\multicolumn{9}{@{}l}{\textit{Accuracy [\si{\centi\metre}] $\downarrow$}} \\
\quad office0 & 2.77 & 3.31 & 3.00 & 3.09 & 3.42 & 2.76 & 2.84 & 3.00 \\
\quad office1 & 2.29 & 1.70 & 1.90 & 1.66 & 1.70 & 2.06 & 1.71 & 1.71 \\
\quad office2 & 3.56 & 3.63 & 3.22 & 3.29 & 3.41 & 3.47 & 3.34 & 3.41 \\
\quad office3 & 6.85 & 6.47 & 6.18 & 6.55 & 6.55 & 6.18 & 6.58 & 6.55 \\
\quad office4 & 2.44 & 2.53 & 2.70 & 2.56 & 2.51 & 2.62 & 2.53 & 2.53 \\
\quad room0 & 2.29 & 2.23 & 2.29 & 2.32 & 2.21 & 2.15 & 2.49 & 2.29 \\
\quad room1 & 2.89 & 2.98 & 2.44 & 3.47 & 2.41 & 2.85 & 2.84 & 2.85 \\
\quad room2 & 2.61 & 2.67 & 2.84 & 2.50 & 2.61 & 2.63 & 2.45 & 2.61 \\
\cmidrule(l){2-9}
\quad Median & 2.69 & 2.83 & 2.77 & 2.83 & 2.56 & 2.69 & 2.68 & \textbf{2.69} \\
\midrule
\multicolumn{9}{@{}l}{\textit{Completion [\si{\centi\metre}] $\downarrow$}} \\
\quad office0 & 2.90 & 5.77 & 3.89 & 5.30 & 4.91 & 3.20 & 3.39 & 3.89 \\
\quad office1 & 3.02 & 1.76 & 2.67 & 1.75 & 1.82 & 2.61 & 1.78 & 1.82 \\
\quad office2 & 2.38 & 4.03 & 2.25 & 2.31 & 2.21 & 2.63 & 2.19 & 2.31 \\
\quad office3 & 3.11 & 3.07 & 3.18 & 2.94 & 2.95 & 2.82 & 3.10 & 3.07 \\
\quad office4 & 2.38 & 2.49 & 3.15 & 2.52 & 2.47 & 2.62 & 2.49 & 2.49 \\
\quad room0 & 2.23 & 2.17 & 2.41 & 2.30 & 2.27 & 2.10 & 2.45 & 2.27 \\
\quad room1 & 7.52 & 7.91 & 2.70 & 9.39 & 2.48 & 6.71 & 3.98 & 6.71 \\
\quad room2 & 4.01 & 3.65 & 4.67 & 2.73 & 2.84 & 3.96 & 2.76 & 3.65 \\
\cmidrule(l){2-9}
\quad Median & 2.96 & 3.36 & 2.93 & 2.63 & 2.47 & 2.73 & 2.63 & \textbf{2.75} \\
\midrule
\multicolumn{9}{@{}l}{\textit{Completion ratio [\%] $\uparrow$}} \\
\quad office0 & 85.5 & 70.3 & 80.6 & 74.7 & 72.8 & 84.6 & 84.8 & 80.6 \\
\quad office1 & 84.1 & 97.3 & 93.7 & 98.2 & 97.4 & 88.1 & 98.0 & 97.3 \\
\quad office2 & 95.4 & 88.6 & 95.8 & 95.8 & 96.5 & 93.4 & 96.5 & 95.8 \\
\quad office3 & 92.0 & 91.0 & 90.3 & 91.6 & 92.8 & 92.7 & 91.0 & 91.6 \\
\quad office4 & 95.5 & 94.2 & 91.6 & 94.6 & 95.9 & 93.2 & 94.2 & 94.2 \\
\quad room0 & 97.9 & 97.7 & 96.3 & 96.8 & 97.3 & 98.0 & 96.2 & 97.3 \\
\quad room1 & 75.9 & 74.7 & 86.9 & 69.2 & 87.4 & 76.1 & 82.4 & 76.1 \\
\quad room2 & 83.9 & 84.6 & 80.8 & 92.1 & 90.5 & 81.9 & 90.6 & 84.6 \\
\cmidrule(l){2-9}
\quad Median & 88.7 & 89.8 & 91.0 & 93.3 & 94.4 & 90.4 & 92.6 & \textbf{91.8} \\
\bottomrule
\end{tabular}

\caption{\sysname's map reconstruction metrics on the Replica dataset, for each seed and sequence. Median values are reported per seed and per sequence. Median values in bold are those used in \Cref{tab:recon}.}
\label{tab:supp:recon_per_seed_replica}
\end{table}

\begin{table}[t]
\centering
\footnotesize
\setlength{\tabcolsep}{2.6pt}
\begin{tabular}{@{}lcccccccc@{}}
\toprule
\multirow{3}{*}{Scene} & \multicolumn{7}{c}{Seed} & \multirow{3}{*}{Median} \\
\cmidrule(lr){2-8}
 & 7 & 42 & 123 & 555 & 999 & 1337 & 2024 & \\
\midrule
\multicolumn{9}{@{}l}{\textit{Accuracy [\si{\centi\metre}] $\downarrow$}} \\
\quad Breakfast & 5.04 & 4.22 & 3.42 & 4.60 & 4.44 & 3.88 & 4.42 & 4.42 \\
\quad Kitchen & 8.71 & 8.17 & 7.07 & 7.37 & 9.21 & 7.38 & 8.09 & 8.09 \\
\quad Green & 4.54 & 4.00 & 3.96 & 5.43 & 3.78 & 5.74 & 3.88 & 4.00 \\
\quad Grey-white & 3.82 & 3.76 & 3.73 & 3.99 & 3.93 & 3.62 & 3.47 & 3.76 \\
\quad Morning & 2.68 & 2.89 & 2.60 & 2.65 & 2.38 & 3.03 & 2.39 & 2.65 \\
\quad Thin & 8.17 & 7.14 & 8.18 & 8.25 & 9.63 & 7.89 & 7.75 & 8.17 \\
\quad White & 11.29 & 11.47 & 12.13 & 12.61 & 11.11 & 12.78 & 10.78 & 11.47 \\
\cmidrule(l){2-9}
\quad Median & 5.04 & 4.22 & 3.96 & 5.43 & 4.44 & 5.74 & 4.42 & \textbf{4.60} \\
\midrule
\multicolumn{9}{@{}l}{\textit{Completion [\si{\centi\metre}] $\downarrow$}} \\
\quad Breakfast & 3.58 & 2.93 & 2.93 & 3.07 & 3.15 & 3.37 & 3.42 & 3.15 \\
\quad Kitchen & 13.60 & 7.69 & 7.85 & 9.39 & 11.51 & 6.87 & 9.62 & 9.39 \\
\quad Green & 6.54 & 4.74 & 2.57 & 6.89 & 2.60 & 11.00 & 3.39 & 4.74 \\
\quad Grey-white & 4.37 & 5.04 & 4.53 & 4.61 & 4.49 & 4.32 & 4.13 & 4.49 \\
\quad Morning & 4.53 & 4.63 & 4.72 & 4.83 & 4.15 & 5.82 & 3.77 & 4.63 \\
\quad Thin & 3.71 & 3.33 & 3.57 & 3.75 & 4.46 & 3.72 & 3.84 & 3.72 \\
\quad White & 4.78 & 4.53 & 4.33 & 4.43 & 4.43 & 4.60 & 4.40 & 4.43 \\
\cmidrule(l){2-9}
\quad Median & 4.53 & 4.63 & 4.33 & 4.61 & 4.43 & 4.60 & 3.84 & \textbf{4.43} \\
\midrule
\multicolumn{9}{@{}l}{\textit{Completion ratio [\%] $\uparrow$}} \\
\quad Breakfast & 80.9 & 88.5 & 88.3 & 87.3 & 85.9 & 85.2 & 84.8 & 85.9 \\
\quad Kitchen & 38.5 & 51.9 & 58.4 & 50.0 & 37.2 & 57.6 & 48.4 & 50.0 \\
\quad Green & 72.0 & 77.9 & 90.4 & 74.1 & 91.0 & 59.1 & 85.4 & 77.9 \\
\quad Grey-white & 73.0 & 70.8 & 72.0 & 70.0 & 70.2 & 73.8 & 76.1 & 72.0 \\
\quad Morning & 74.9 & 72.5 & 79.0 & 74.6 & 79.4 & 69.3 & 80.6 & 74.9 \\
\quad Thin & 83.0 & 85.3 & 84.1 & 80.3 & 73.0 & 83.4 & 81.5 & 83.0 \\
\quad White & 65.7 & 66.8 & 69.6 & 67.6 & 71.7 & 67.2 & 70.2 & 67.6 \\
\cmidrule(l){2-9}
\quad Median & 73.0 & 72.5 & 79.0 & 74.1 & 73.0 & 69.3 & 80.6 & \textbf{73.8} \\
\bottomrule
\end{tabular}

\caption{\sysname's map reconstruction metrics on the Synthetic dataset, for each seed and sequence. Median values are reported per seed and per sequence. Median values in bold are those used in \Cref{tab:recon}.}
\label{tab:supp:recon_per_seed_synthetic}
\end{table}

\begin{figure*}[p]
\centering
\includegraphics[width=\linewidth]{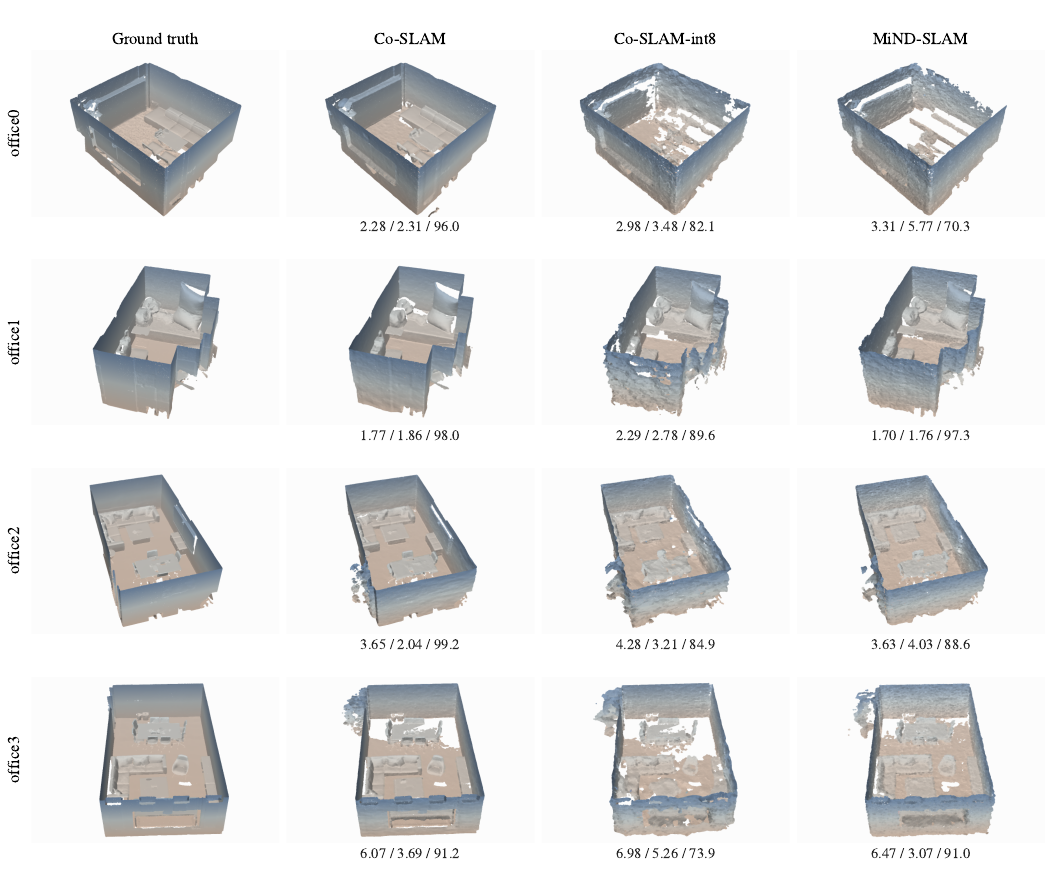}
\caption{Meshes of seed 42 on Replica, \texttt{office0} to \texttt{office3}, one scene per row: ground truth, Co-SLAM, Co-SLAM-int8, i.e., Co-SLAM-int8, random of \Cref{tab:position,tab:recon}, and \sysname.}
\label{fig:recon_replica_1}
\end{figure*}

\begin{figure*}[p]
\centering
\includegraphics[width=\linewidth]{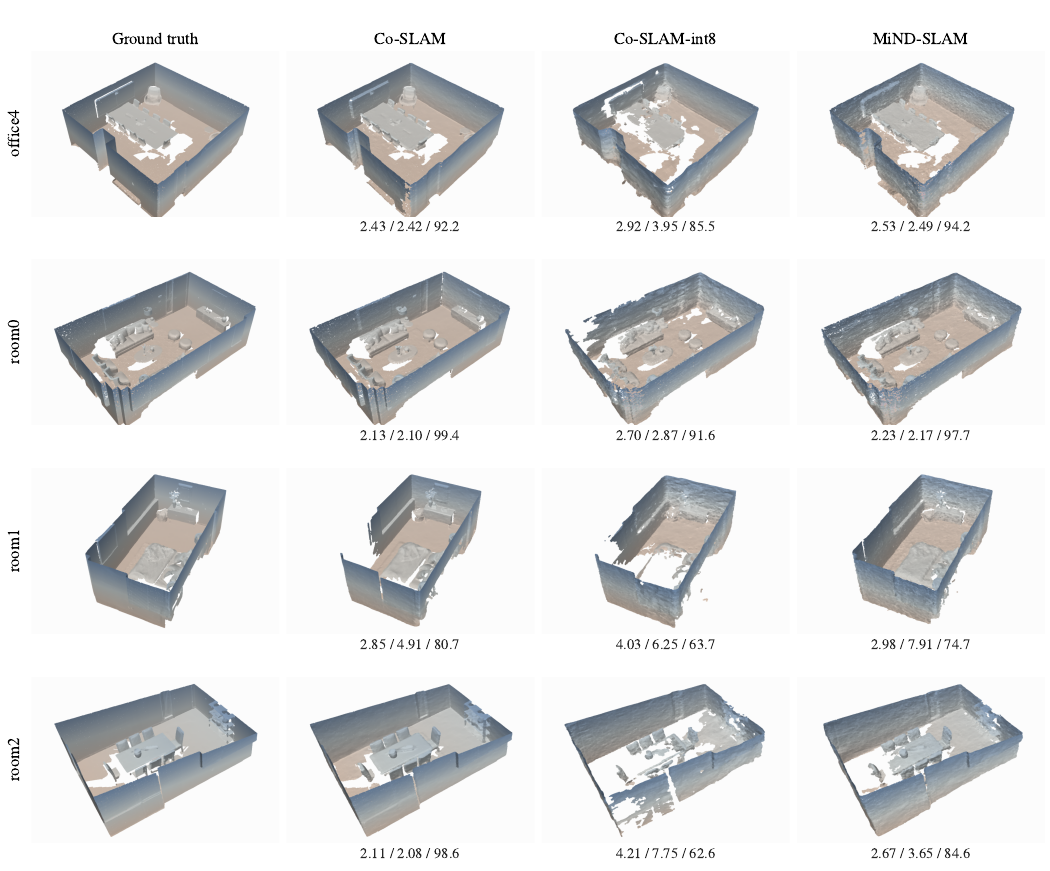}
\caption{Meshes of seed 42 on Replica, \texttt{office4} and \texttt{room0} to \texttt{room2}, one scene per row: ground truth, Co-SLAM, Co-SLAM-int8, i.e., Co-SLAM-int8, random of \Cref{tab:position,tab:recon}, and \sysname.}
\label{fig:recon_replica_2}
\end{figure*}

\begin{figure*}[p]
\centering
\includegraphics[width=\linewidth]{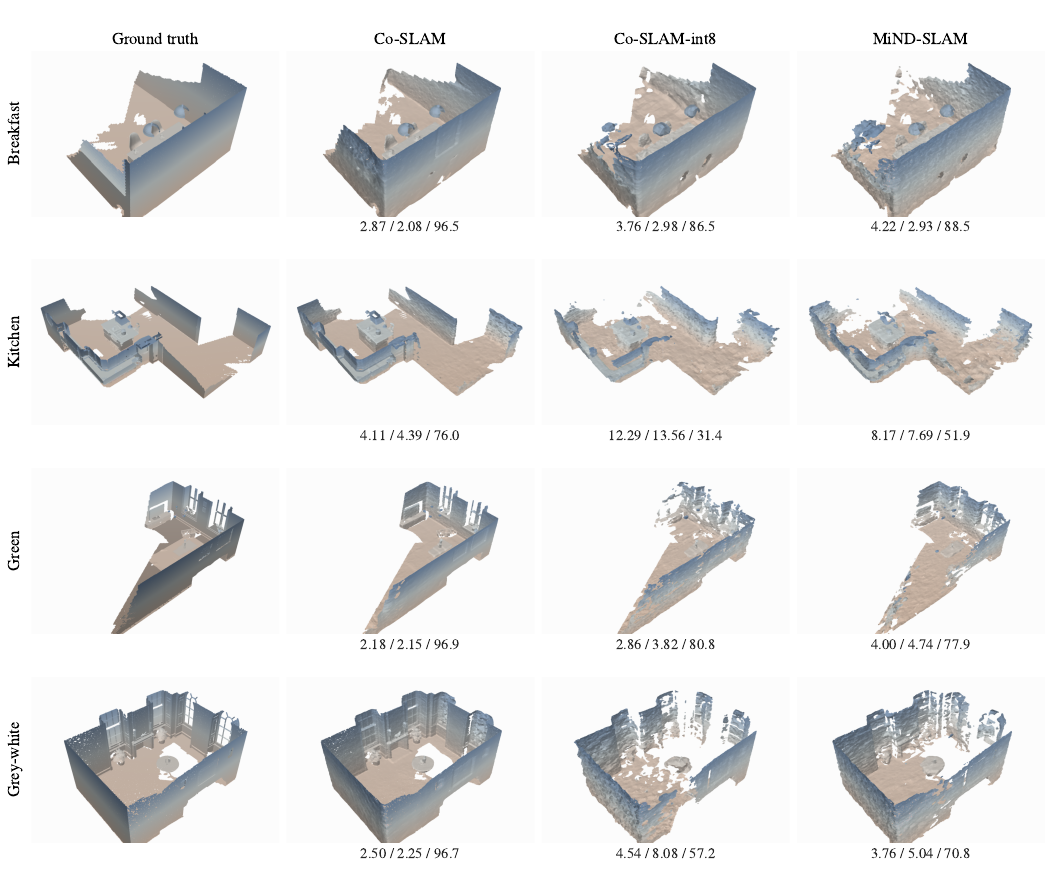}
\caption{Meshes of seed 42 on Synthetic, breakfast room to grey-white room, one scene per row: ground truth, Co-SLAM, Co-SLAM-int8, i.e., Co-SLAM-int8, random of \Cref{tab:position,tab:recon}, and \sysname.}
\label{fig:recon_synthetic_1}
\end{figure*}

\begin{figure*}[p]
\centering
\includegraphics[width=\linewidth]{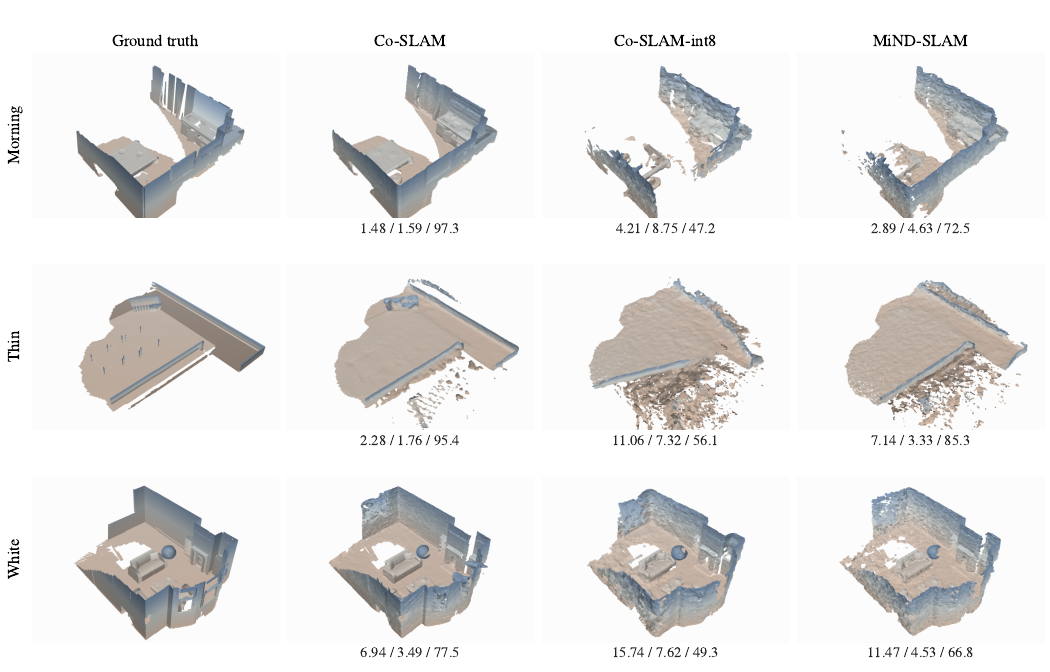}
\caption{Meshes of seed 42 on Synthetic, morning apartment to white room, one scene per row: ground truth, Co-SLAM, Co-SLAM-int8, i.e., Co-SLAM-int8, random of \Cref{tab:position,tab:recon}, and \sysname.}
\label{fig:recon_synthetic_2}
\end{figure*}

\paragraph{Reconstruction accuracy.} \Cref{tab:supp:recon_per_seed_replica,tab:supp:recon_per_seed_synthetic} expand the reconstruction results of \Cref{tab:recon} to every scene and seed, on the Replica and Synthetic datasets, respectively.
To evaluate the reconstruction, we extract a triangle mesh from the map at the end of every run, i.e., the zero level set of its SDF.
We evaluate the accuracy, completion, and completion ratio of every mesh; the medians, highlighted in bold, match those reported in \Cref{tab:recon}.
We evaluate all meshes, including our Co-SLAM reruns, using the same procedure.
We remove reconstructed geometry that is not visible in the ground-truth depth frames.
\Cref{fig:recon_replica_1,fig:recon_replica_2,fig:recon_synthetic_1,fig:recon_synthetic_2} report the 3D reconstruction of all the scenes of the Replica and Synthetic datasets with the ground truth, Co-SLAM, Co-SLAM-int8, and \sysname.

\Cref{tab:supp:recon_per_seed_replica,tab:supp:recon_per_seed_synthetic,tab:supp:accuracy_per_seed} highlights two effects from the per-seed results.
On Kitchen, the two runs (seed 7 and 999) with the largest ATE (10.56 and \SI{11.73}{\centi\meter}) also have the lowest completion ratios, \SI{37.2}{\percent} and \SI{38.5}{\percent}, compared with \SIrange{48.4}{58.4}{\percent} for the other five runs.
On Replica, the lowest median completion ratios occur on \texttt{office0} and \texttt{room1}, reaching \SI{80.6}{\percent} and \SI{76.1}{\percent}, respectively, corresponding to the highest ATE errors.
Our reconstruction evaluation uses the same principle as ESLAM~\cite{johari2023eslam}: a vertex of the reconstructed or ground-truth mesh is kept if, in at least one frame, it lies in the field of view of the camera and at most a small margin behind the surface that the ground-truth depth shows at the pixel where it appears, which removes, for example, a wrong surface behind a wall.
However, our method differs from ESLAM mainly in the following details: we keep a vertex that appears at a pixel without a ground-truth depth value, whereas ESLAM removes it; we do not align the meshes with the iterative closest point algorithm, since every system starts at the ground-truth pose of the first frame.
As an example in our implementation, a wrong surface behind a wall is also considered in the evaluation when the wall depth is missing, which may result in increased accuracy errors.
As an example, on the Synthetic scene White, where \SI{2.5}{\percent} of the ground-truth depth pixels are missing, this may explain an apparent contradiction: \sysname tracks White best among the Synthetic scenes (median ATE \SI{2.51}{\centi\meter}, \Cref{tab:supp:accuracy_per_seed}), yet its accuracy error there is the highest (\SI{11.47}{\centi\meter}, \Cref{tab:supp:recon_per_seed_synthetic}).

\section{Hyperparameters ablation study}

This section extends the ablations in \Cref{sec:results:design} by evaluating three design choices of \sysname: \textit{i}) relevance-based pixel sampling, \textit{ii}) the data type of the learning state, the tracker's optimizer, and \textit{iii}) its iteration budget.
All configurations are evaluated on the same 18 scenes using seven random seeds per scene.
Each run is compared with \sysname using the same scene and seed, for a total of 126 comparisons.
In \Cref{tab:supp:abl_precision,tab:supp:abl_adam_test} we define B/W as the number of runs in which a given configuration is better/worse, in terms of ATE, than the reference one, respectively.
$p$ is the p-value of the two-sided sign test defined in \Cref{sec:results:design}.
We call a difference significant when $p<0.01$, i.e., when, if the two configurations were equally good, a split of the runs at least this uneven would occur with a probability below \SI{1}{\percent}.

\paragraph{Relevance-based pixel sampling.}
\Cref{tab:supp:lambda} varies the uniform sampling weight $\lambda$ of \Cref{eq:band} (\Cref{sec:method:sampling}); $\lambda=1$ samples the 256 tracking pixels uniformly, without relevance-based sampling.
The value $\lambda=0.3$ of \sysname gives the lowest median ATE on all three datasets among the tested values.
Without the uniform term, i.e., $\lambda=0$, the ATE is higher in 85 of the 126 runs ($p=1.1\cdot10^{-4}$), mostly on Synthetic (40 of 49 runs).
With uniform tracking pixels, i.e., $\lambda=1$, the ATE is higher in 79 of the 126 runs ($p=0.006$), especially on TUM RGB-D (20 of 21 runs).
With $\lambda=0.6$, the runs split evenly (61 better, 65 worse, $p=0.79$), but one run diverges and exceeds \SI{1}{\meter}.

\begin{table}[t]
\centering\footnotesize
\begin{tabular}{@{}lccccccc@{}}
\toprule
 & \multicolumn{3}{c}{Median ATE [\si{\centi\metre}]} & \multicolumn{2}{c}{Runs above} & \multicolumn{2}{c}{All 126 runs} \\
\cmidrule(lr){2-4}\cmidrule(lr){5-6}\cmidrule(l){7-8}
$\lambda$ & TUM & Replica & Synth. & \SI{10}{\centi\metre} & \SI{1}{\metre} & B/W & $p$ \\
\midrule
0 & 2.90 & 2.56 & 3.26 & 4 & 0 & 41/85 & $1.1{\cdot}10^{-4}$ \\
\rowcolor[HTML]{F1F0EC}0.3 & 2.83 & 2.18 & 3.12 & 2 & 0 & -- & -- \\
0.6 & 2.98 & 2.31 & 3.34 & 1 & 1 & 61/65 & 0.79 \\
1 & 3.49 & 2.51 & 3.54 & 8 & 1 & 47/79 & 0.006 \\
\bottomrule
\end{tabular}

\caption{Effect of the uniform sampling weight $\lambda$ on ATE, evaluated across 18 scenes with seven seeds each.}
\label{tab:supp:lambda}
\end{table}

\begin{table*}[t]
\centering
\footnotesize
\setlength{\tabcolsep}{4pt}
\definecolor{prc0}{HTML}{2A78D6}
\definecolor{prc1}{HTML}{6A3D9A}
\definecolor{prc2}{HTML}{B2182B}
\definecolor{prc3}{HTML}{F0027F}
\definecolor{prc4}{HTML}{F46D43}
\definecolor{prc5}{HTML}{35978F}
\definecolor{prc6}{HTML}{66A61E}
\definecolor{prc7}{HTML}{E6AB02}
\definecolor{prc8}{HTML}{8C510A}
\definecolor{prc9}{HTML}{117733}
\definecolor{prc10}{HTML}{DE77AE}
\definecolor{prc11}{HTML}{AA4499}
\def\prcC#1#2{\tikz[baseline=-0.6ex]\draw[#1,fill=#2,line width=0.6pt](0,0)circle(0.72mm);}
\def\prcS#1#2{\tikz[baseline=-0.6ex]\draw[#1,fill=#2,line width=0.6pt](-0.65mm,-0.65mm)rectangle(0.65mm,0.65mm);}
\def\prcT#1#2{\tikz[baseline=-0.6ex]\draw[#1,fill=#2,line width=0.6pt,line join=round](0,0.85mm)--(-0.8mm,-0.55mm)--(0.8mm,-0.55mm)--cycle;}
\def\prcD#1#2{\tikz[baseline=-0.6ex]\draw[#1,fill=#2,line width=0.6pt,line join=round](0,0.85mm)--(0.7mm,0)--(0,-0.85mm)--(-0.7mm,0)--cycle;}
\def\prcStar#1{\tikz[baseline=-0.6ex]\fill[#1](90:1.1mm)--(126:0.45mm)--(162:1.1mm)--(198:0.45mm)--(234:1.1mm)--(270:0.45mm)--(306:1.1mm)--(342:0.45mm)--(18:1.1mm)--(54:0.45mm)--cycle;}
\begin{tabular}{@{}clllcccccccccc@{}}
\toprule
 & \multicolumn{3}{c}{State format} & \multicolumn{2}{c}{Memory [kB]} & \multicolumn{2}{c}{All 126 runs} & \multicolumn{2}{c}{TUM RGB-D} & \multicolumn{2}{c}{Replica} & \multicolumn{2}{c}{Synthetic} \\
\cmidrule(lr){2-4}\cmidrule(lr){5-6}\cmidrule(lr){7-8}\cmidrule(lr){9-10}\cmidrule(lr){11-12}\cmidrule(l){13-14}
\# & Hash grid & Gradients & Adam moments & L2 & PSRAM & $\Delta$ATE [cm] & B/W & B/W & $p$ & B/W & $p$ & B/W & $p$ \\
\midrule
\prcStar{prc0} & \cellcolor{prc0!30}\textbf{int8} & \cellcolor{prc0!30}\textbf{int16} & \cellcolor{prc0!30}\textbf{int8} & \textbf{396} & \textbf{256} & -- & -- & -- & -- & -- & -- & -- & -- \\
\midrule
1\,\prcC{prc1}{white} & \cellcolor{prc1!30}FP32 & \cellcolor{prc1!30}int16 & \cellcolor{prc1!30}int8 & 780 & 256 & 0.00 & 62/64 & 9/12 & 0.66 & 25/31 & 0.50 & 28/21 & 0.39 \\
2\,\prcC{prc2}{prc2} & \cellcolor{prc2!30}int4 & \cellcolor{prc2!30}int16 & \cellcolor{prc2!30}int8 & 332 & 256 & $+$0.49 & 17/109 & 4/17 & 0.007 & 5/51 & $1.2{\cdot}10^{-10}$ & 8/41 & $2.0{\cdot}10^{-6}$ \\
\midrule
3\,\prcS{prc3}{white} & \cellcolor{prc3!30}int8 & \cellcolor{prc3!30}FP32 & \cellcolor{prc3!30}int8 & 652 & 256 & $-$0.02 & 67/59 & 9/12 & 0.66 & 30/26 & 0.69 & 28/21 & 0.39 \\
4\,\prcS{prc4}{white} & \cellcolor{prc4!30}int8 & \cellcolor{prc4!30}int8 & \cellcolor{prc4!30}int8 & 268 & 256 & $+$0.05 & 53/73 & 9/12 & 0.66 & 20/36 & 0.04 & 24/25 & 1.00 \\
5\,\prcS{prc5}{prc5} & \cellcolor{prc5!30}int8 & \cellcolor{prc5!30}int4 & \cellcolor{prc5!30}int8 & 204 & 256 & $+$1.21 & 8/118 & 5/16 & 0.03 & 3/53 & $8.1{\cdot}10^{-13}$ & 0/49 & $3.6{\cdot}10^{-15}$ \\
\midrule
6\,\prcT{prc6}{white} & \cellcolor{prc6!30}int8 & \cellcolor{prc6!30}int16 & \cellcolor{prc6!30}FP32 & 392 & 1024 & 0.00 & 64/62 & 10/11 & 1.00 & 32/24 & 0.35 & 22/27 & 0.57 \\
7\,\prcT{prc7}{prc7} & \cellcolor{prc7!30}int8 & \cellcolor{prc7!30}int16 & \cellcolor{prc7!30}int4 & 396 & 128 & $+$0.37 & 23/103 & 6/15 & 0.08 & 5/51 & $1.2{\cdot}10^{-10}$ & 12/37 & $4.7{\cdot}10^{-4}$ \\
\midrule
8\,\prcD{prc8}{white} & \cellcolor{prc8!30}FP32 & \cellcolor{prc8!30}FP32 & \cellcolor{prc8!30}int8 & 1036 & 256 & $-$0.05 & 75/51 & 9/12 & 0.66 & 36/20 & 0.04 & 30/19 & 0.15 \\
9\,\prcD{prc9}{prc9} & \cellcolor{prc9!30}int4 & \cellcolor{prc9!30}int8 & \cellcolor{prc9!30}int8 & 204 & 256 & $+$0.51 & 17/109 & 5/16 & 0.03 & 6/50 & $1.0{\cdot}10^{-9}$ & 6/43 & $5.7{\cdot}10^{-8}$ \\
10\,\prcD{prc10}{prc10} & \cellcolor{prc10!30}int4 & \cellcolor{prc10!30}int4 & \cellcolor{prc10!30}int8 & 140 & 256 & $+$2.29 & 4/122 & 2/19 & $2.2{\cdot}10^{-4}$ & 2/54 & $4.4{\cdot}10^{-14}$ & 0/49 & $3.6{\cdot}10^{-15}$ \\
11\,\prcD{prc11}{prc11} & \cellcolor{prc11!30}int8 & \cellcolor{prc11!30}int8 & \cellcolor{prc11!30}int4 & 268 & 128 & $+$0.43 & 18/108 & 5/16 & 0.03 & 5/51 & $1.2{\cdot}10^{-10}$ & 8/41 & $2.0{\cdot}10^{-6}$ \\
\bottomrule
\end{tabular}

\caption{
Formats of the hash-grid features, their gradients, and the Adam moments. Colors and markers as in \Cref{fig:supp:precision_tradeoff}.
Each configuration is compared with paired runs with a reference that has the state formats of \sysname~(\protect\prcStar{prc0}). Memory reports the learning state without the keyframes. $\Delta$ATE: median of the paired ATE differences of each variation w.r.t. our \sysname over the 126 runs; positive $\Delta$ATE represents a worse error compared to \sysname.}
\label{tab:supp:abl_precision}
\end{table*}

\begin{figure}[t]
\centering
\includegraphics[width=\linewidth]{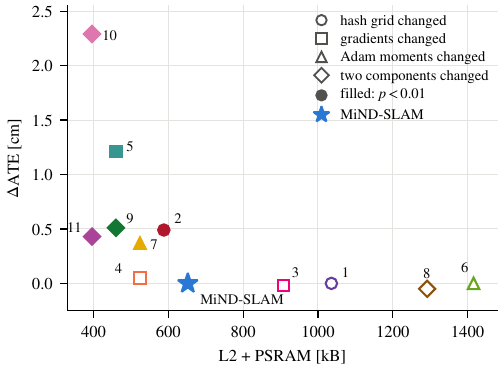}
\caption{Median paired ATE difference for the configurations of \Cref{tab:supp:abl_precision}. Filled markers represent significant changes in ATE w.r.t. \sysname ($p<0.01$).}
\label{fig:supp:precision_tradeoff}
\end{figure}

\paragraph{Data types used.}
\Cref{tab:supp:abl_precision} evaluates the effect of the numerical precision of the learning state, including hash-grid features, their gradients, and Adam moments, on the ATE over the 18 scenes of the three datasets, using seven random seeds per scene.
The reference configuration, i.e.,  our \sysname, uses int8 hash-grid features, int16 gradients, and int8 Adam moments.
Increasing precision of any of these three components to FP32 does not significantly improve ATE on any dataset.
The hash-grid features and their gradients reside in L2, because every SDF query reads the features and every backward pass updates the gradients at scattered positions of the hash grid, which requires fast on-chip memory.
Storing both in FP32 would therefore increase the L2 memory by \SI{640}{\kilo\byte}.
The Adam moments instead reside in the PSRAM, because only the Adam update accesses them, once per mapping iteration, which tolerates the slower off-chip memory.
In FP32, they would increase the PSRAM usage from \SI{256}{\kilo\byte} to \SI{1024}{\kilo\byte} (4$\times$).

Conversely, using int4 for any component of the learning state significantly increases ATE across the 126 runs ($p<0.01$), with median differences ranging from \SI{0.37}{\centi\meter} to \SI{2.29}{\centi\meter}.
Int4 hash-grid features significantly increase ATE on all three datasets, with a median paired difference of \SI{0.49}{\centi\meter}.
Int4 gradients and Adam moments significantly increase ATE only on Replica and Synthetic, with median paired differences of \SI{1.21}{\centi\meter} and \SI{0.37}{\centi\meter}, respectively.
Beyond the ATE differences reported in \Cref{tab:supp:abl_precision}, int4 gradients lead to low robustness in tracking: 32 of the 49 Synthetic runs diverge (ATE above \SI{1}{\meter}), compared with five using int4 Adam moments and none using int4 hash-grid features.
We further evaluate the effect of reducing the precision of pairs of two components of the learning state simultaneously, and compare it to \sysname.
Combining int4 hash-grid features with int8 gradients increases the median paired ATE by \SI{0.51}{\centi\meter}, while combining int8 gradients with int4 Adam moments increases it by \SI{0.43}{\centi\meter}.
The largest degradation occurs when both hash-grid features and gradients use int4, increasing the median paired ATE by \SI{2.29}{\centi\meter} relative to \sysname.

Finally, int8 gradients are the only low-precision variant without a significant ATE difference.
They halve gradient storage in L2 to \SI{128}{\kilo\byte}, but cause one of the 126 runs to diverge, compared with none for \sysname.
Overall, as \Cref{fig:supp:precision_tradeoff} shows, high precision data types only increase the memory footprint, whereas low precision ones reduce it at the cost of a higher ATE or, for int8 gradients, of one diverged run.
We therefore store the hash-grid features and the Adam moments in int8, the lowest tested precision that does not increase the ATE.
For the gradients, a single diverged run out of 126 is weak evidence against int8, but we keep int16 as a safety margin, at the cost of \SI{128}{\kilo\byte} of L2.

\begin{table*}[t]
\centering
\footnotesize
\setlength{\tabcolsep}{3.5pt}
\begin{tabular}{@{}lcccccccccccc@{}}
\toprule
 & \multicolumn{4}{c}{TUM RGB-D} & \multicolumn{4}{c}{Replica} & \multicolumn{4}{c}{Synthetic} \\
\cmidrule(lr){2-5}\cmidrule(lr){6-9}\cmidrule(l){10-13}
Tracker & Median & B/W & $p$ & $>$\SI{10}{\centi\metre} & Median & B/W & $p$ & $>$\SI{10}{\centi\metre} & Median & B/W & $p$ & $>$\SI{10}{\centi\metre} \\
\midrule
LM, ours & 2.83 & -- & -- & 0 & 2.18 & -- & -- & 0 & 3.12 & -- & -- & 2 \\
LM, at most 3 accepted steps & 3.05 & 5/16 & 0.03 & 1 & 2.21 & 28/28 & 1.00 & 0 & 3.07 & 21/28 & 0.39 & 2 \\
LM, at most 10 accepted steps & 3.11 & 4/17 & 0.007 & 0 & 2.32 & 24/32 & 0.35 & 0 & 3.23 & 21/28 & 0.39 & 3 \\
\midrule
Adam, 10 iterations & 4.38 & 0/21 & $9.5{\cdot}10^{-7}$ & 4 & 3.98 & 6/50 & $1.0{\cdot}10^{-9}$ & 0 & 8.12 & 4/45 & $8.2{\cdot}10^{-10}$ & 12 \\
Adam, 20 iterations & 3.27 & 0/21 & $9.5{\cdot}10^{-7}$ & 1 & 2.43 & 22/34 & 0.14 & 0 & 3.73 & 7/42 & $3.6{\cdot}10^{-7}$ & 4 \\
\bottomrule
\end{tabular}

\caption{Comparison of LM and Adam optimizers with varying number of iterations.}
\label{tab:supp:abl_adam_test}
\end{table*}

\begin{figure*}[t]
\centering
\includegraphics[width=\linewidth]{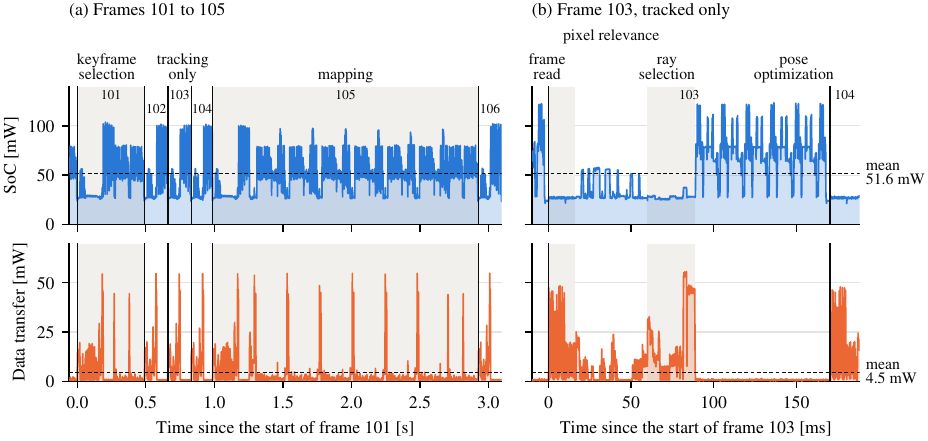}
  \caption{Power of the SoC (top) and of the data transfer from PSRAM (bottom) of GAP9 while \sysname runs on \texttt{fr1/desk}. (a) Frames 101 to 105, i.e., a frame that also selects a keyframe, three frames that are only tracked, and a mapping frame (means over \SI{1}{\milli\second} intervals). (b) Frame 103, which is only tracked (means over \SI{0.1}{\milli\second} intervals) with its marked phases. The dashed line reports the means over the scene, i.e., \SI{51.6}{\milli\watt} for the SoC and \SI{4.5}{\milli\watt} for the memory.}
\label{fig:power_profiling}
\end{figure*}

\paragraph{Tracking optimizer.}
\Cref{tab:supp:abl_adam_test} compares LM with the Adam optimizer, varying the number of steps for LM and iterations of Adam, while keeping the residuals, Jacobian, and all other components of \sysname unchanged.
When using Adam, we reset its optimizer moments at each frame.
For LM, we distinguish between a \textit{step}, corresponding to an accepted pose update, and a \textit{trial}, corresponding to a proposed update evaluated for acceptance.
A step may require multiple trials, which adjust the damping of the Levenberg-Marquardt optimization without recomputing the Jacobian.

We compare the computational cost of the two optimizers by counting how many times per frame each evaluates the SDF over all query points, with or without its spatial gradient.
Adam computes the SDF and its spatial gradient at every iteration, since each of its updates follows the current gradient, including the initial SDF evaluation at the pose predicted by the constant-velocity model; 10 Adam iterations require 11 evaluations per frame.
LM instead computes the spatial gradient only once per step to build the Jacobian of the linearized problem, and evaluates each trial pose with the SDF alone to test whether the loss decreases.
On average, LM requires 11.4 evaluations per frame: one at the predicted pose, 4.6 with the spatial gradient, one per step, and 5.8 without it, one per trial pose.

Despite requiring a similar number of SDF evaluations, Adam with 10 iterations computes spatial gradients more than twice as often as LM and significantly increases ATE on all three datasets.
On Synthetic, the number of runs exceeding \SI{10}{\centi\meter} ATE increases from 2 to 12, two of which diverge.
Increasing Adam to 20 iterations, i.e., requiring 21 SDF evaluations per frame, is still significantly worse than \sysname on both TUM RGB-D and Synthetic datasets, whereas on Replica the difference is not statistically significant according to our sign test.
We also evaluate the effect of the LM step budget, where reducing the maximum number of accepted steps from 5 to 3 yields no significant ATE difference on any dataset.
Conversely, increasing it to 10 provides no significant improvement and significantly increases ATE on the TUM RGB-D dataset.

These results suggest that the accuracy of our tracker comes from the joint, damped update of the six-pose parameters rather than from the number of iterations, and that five accepted steps are sufficient.
Our tracker is therefore at least as accurate as every tested alternative, and more accurate than Adam at a comparable or higher cost.

\section{\sysname on GAP9}
\label{sec:supp:gap9}

This section details the latency and power measurements of \sysname on GAP9, complementing the results in \Cref{sec:results:device}.
We report the execution time of each algorithmic phase and the power consumption of the SoC and external memories.

\paragraph{Experimental setup.}
For hardware profiling, we randomly selected the TUM RGB-D \texttt{fr1/desk} sequence, which contains 592 frames.
Due to the \SI{64}{\mega\byte} capacity of the board's external flash, we store only the first 250 frames, which fit within the available storage.
These frames are read sequentially from flash to emulate a camera.
This limitation applies only to the storage of the recorded dataset: during normal operation, \sysname processes frames in chronological order, without requiring the entire sequence in memory.
The first frame initializes the map and is not included in the performance measurements.
All reported latency and power measurements are therefore averaged over the remaining 249 frames.
As described in \Cref{sec:method:mapping,sec:method:replay}, \sysname tracks every incoming frame and additionally performs the keyframe selection and mapping every five frames.
Keyframe selection can also be randomly performed on frames without mapping with a 10\% probability.
Consequently, the execution time and energy consumption vary depending on the operations performed on each frame.

\begin{table}[t]
  \centering
  \small
  \begin{tabular}{@{}lrr@{}}
\toprule
\textbf{Algorithmic phase} & \textbf{Time} [\si{\milli\second}] & \textbf{Executions} \\
\midrule
\rowcolor[gray]{0.93}
\multicolumn{1}{@{}l}{\textbf{Tracking} (\textit{Every frame})} & \textbf{164} & \textbf{249} \\
\quad Frame read & 15 & 249 \\
\quad Pixel relevance \numberincircle{1} & 43 & 249 \\
\quad Ray selection \numberincircle{1} & 27 & 249 \\
\quad Pose optimization \numberincircle{2} & 77 & 249 \\
\midrule
\rowcolor[gray]{0.93}
\multicolumn{1}{@{}l}{\textbf{Keyframe handling}}
    & \textbf{267} & \textbf{67} \\
\quad Keyframe preparation \numberincircle{5} & 98 & 67 \\
\quad Keyframe selection, buffer not full \numberincircle{5} & 1 & 15 \\
\quad Keyframe selection, buffer full \numberincircle{5} & 217 & 52 \\

\midrule
\rowcolor[gray]{0.93}
\multicolumn{1}{@{}l}{\textbf{Mapping} (\textit{Every 5 frames, 6 iterations})} & \textbf{1452} & \textbf{49} \\
\quad Mapping (1 iteration) \numberincircle{3} & 242 & 294 \\
\qquad $\vdash$ Ray batch sampling & 29 &  \\
\qquad $\vdash$ Map gradients & 112 &  \\
\qquad $\vdash$ Quantized Adam update & 42 &  \\
\qquad $\llcorner$ Pose refinement & 56 &  \\
\midrule
\rowcolor[gray]{0.93}
\textbf{Map initialization} (\textit{First frame only}) & \textbf{8692} & \textbf{1} \\
\bottomrule
\end{tabular}

  \caption{Timing analysis of \sysname running on GAP9 over the first 250 frames of \texttt{fr1/desk}, with algorithmic phases, execution time per iteration, and number of total executions over the 250 frames.}
  \label{tab:supp:latency}
\end{table}

\paragraph{Latency.}
\Cref{tab:supp:latency} reports the mean execution time of each algorithmic phase on GAP9.
The first frame initializes the map in \SI{8.7}{\second}.
Tracking, performed on every frame, takes
\SI{164}{\milli\second}, including \SI{15}{\milli\second} for reading the input frame, \SI{43}{\milli\second} for pixel relevance computation, \SI{27}{\milli\second} for ray selection, and \SI{77}{\milli\second} for pose optimization.
Keyframe handling adds \SI{267}{\milli\second} on average, including \SI{98}{\milli\second} for preparation and \SI{169}{\milli\second} for selection.
Selection takes approximately \SI{1}{\milli\second} while the keyframe buffer has available slots, increasing to \SI{217}{\milli\second} once it is full, starting from frame 55.
Every fifth frame additionally performs six mapping iterations, each taking \SI{242}{\milli\second}, bringing the total latency of a mapping frame to approximately \SI{1.9}{\second}.

\begin{figure*}[t]
  \centering
  \includegraphics[width=\textwidth]{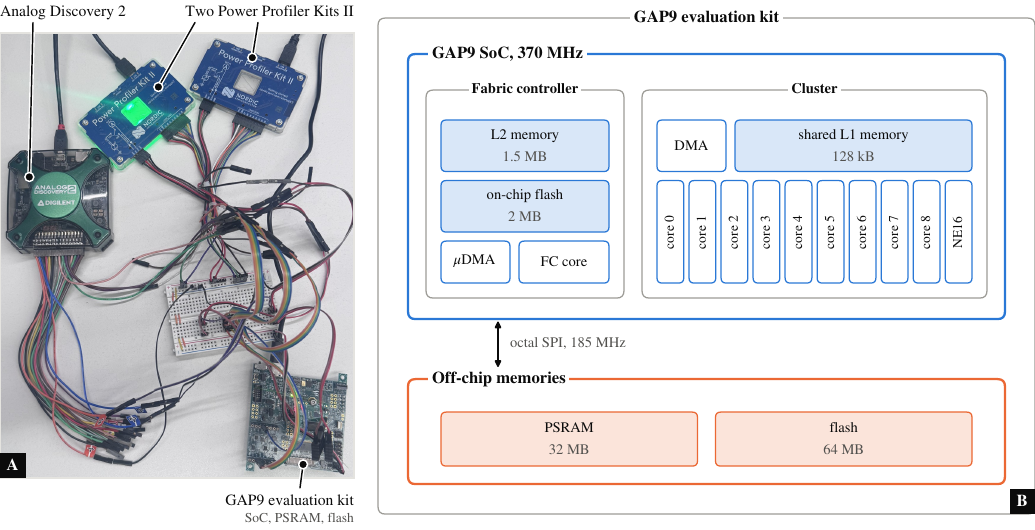}
  \caption{Power measurement setup. (A) Test bench with the GAP9 evaluation kit, the two Nordic Power Profiler Kits II (PPK2), and the Analog Discovery 2. (B) Block diagram of the GAP9 evaluation kit.}
  \label{fig:supp:power_setup}
\end{figure*}

Of the 249 measured frames, 182 perform only tracking, 49 perform tracking and mapping, and 18 perform tracking and keyframe selection without mapping.
Excluding the first frame, the latency averaged over all frames is \SI{0.52}{\second}, i.e., \sysname achieves a throughput of \SI{1.91}{\frame\per\second}, with the mapping frames taking \SI{71}{\percent} of the time.
\Cref{fig:power_profiling}-(a) illustrates the different execution times over five consecutive frames (101--105), which include three tracking-only frames, one frame with keyframe selection, and one mapping frame.
\Cref{fig:power_profiling}-(b) instead shows a execution time breakdown of tracking only.

\paragraph{Power profiling.}
We measure the power consumption of the GAP9 SoC and off-chip memories (PSRAM and flash) using two Nordic Power Profiler Kits \footnote{\url{https://www.nordicsemi.com/Products/Development-hardware/Power-Profiler-Kit-2}} for current measurements, and an Analog Discovery 2\footnote{\url{https://digilent.com/reference/test-and-measurement/analog-discovery-2/start}} for voltage measurements of both the SoC and off-chip memories (\Cref{fig:supp:power_setup}).
The external-memory current is measured across the board's uncalibrated 0.5\,$\Omega$ shunt resistor, with an estimated uncertainty of \SI{10}{\percent}.
On average, the SoC draws \SI{29.3}{\milli\ampere}, i.e., \SI{51.6}{\milli\watt}, and the memory \SI{2.49}{\milli\ampere}, i.e., \SI{4.5}{\milli\watt}.
The total average power consumption is therefore \SI{56.1}{\milli\watt}, corresponding to an average energy consumption of \SI{29.6}{\milli\joule} per frame.
The low average memory power results from the off-chip memories being active only during data transfers to and from L2.

Energy consumption varies with the operations performed
on each frame.
Tracking-only consume \SI{9.6}{\milli\joule},  additionally performing keyframe selection consume \SI{22.2}{\milli\joule}, and performing tracking and mapping consume \SI{106.4}{\milli\joule}.
Although mapping is performed only every fifth frame, these frames account for \SI{71}{\percent} of the total energy consumption.
\Cref{fig:power_profiling} illustrates detailed power consumption of the individual
processing phases.

These results on the GAP9 embedded system demonstrate how \sysname can be deployed on ULP hardware with a sub-\SI{100}{\milli\watt} power figure, opening the way towards novel applications and use cases in the domain of miniaturized robots and wearable devices, such as smart glasses.

\end{document}